%% file: main.tex
\documentclass[10pt,twocolumn,letterpaper]{article}
\input{solpa}
\makeatletter
\apptocmd{\@maketitle}{\input{sections/00_teaser}}{}{\PackageError{solpa}{Could not attach the overview figure}{}}
\makeatother
\begin{document}
\maketitle
\input{sections/00_abstract}
\input{sections/01_introduction}
\input{sections/figure_method}
\input{sections/02_related_work}
\input{sections/04_method}
\input{sections/05_experiments}
\input{sections/06_conclusion}
\input{sections/07_llm_statement}
\clearpage
{\small
\bibliographystyle{ieeenat_fullname}
\bibliography{references}
}

\clearpage
\onecolumn
\begin{center}
 {\Large\bfseries Supplementary Material\par}
\end{center}
\appendix
\acresetall
\setcounter{figure}{0}
\setcounter{table}{0}
\setcounter{equation}{0}
\renewcommand{\thefigure}{S\arabic{figure}}
\renewcommand{\thetable}{S\arabic{table}}
\renewcommand{\theequation}{S\arabic{equation}}
\renewcommand{\theHfigure}{supp.\arabic{figure}}
\renewcommand{\theHtable}{supp.\arabic{table}}
\renewcommand{\theHequation}{supp.\arabic{equation}}
\input{sections/08_appendix}
\input{sections/07_statements}

\end{document}

%% file: solpa.tex
\usepackage[pagenumbers]{cvpr}
\input{preamble}

\definecolor{cvprblue}{rgb}{0.21,0.49,0.74}
\usepackage[pagebackref,breaklinks,colorlinks,allcolors=cvprblue]{hyperref}
\title{SOLPA: Learning Proactive Assistance from Video with Optional Task Graphs}
\author{Xiaomeng Zhu$^{1}$ \quad Fengming Zhu$^{1}$ \quad Yufei Huang$^{2}$ \quad Haotian Liang$^{3}$\\
MingKang Chen$^{2}$ \quad Xiangli Shi$^{4}$ \quad Xuantang Xiong$^{2}$ \quad Fangzhen Lin$^{1}$\\[3pt]
{\small $^{1}$The Hong Kong University of Science and Technology \quad $^{2}$Tencent}\\
{\small $^{3}$The University of Hong Kong \quad $^{4}$Tsinghua University}}
\hypersetup{pdftitle={SOLPA: Learning Proactive Assistance from Video with Optional Task Graphs},pdfauthor={Xiaomeng Zhu, Fengming Zhu, Yufei Huang, Haotian Liang, MingKang Chen, Xiangli Shi, Xuantang Xiong, Fangzhen Lin}}

%% file: preamble.tex
\usepackage[T1]{fontenc}
\usepackage{array,tabularx,multirow,colortbl}
\usepackage{float,listings}
\usepackage[most]{tcolorbox}
\usepackage{microtype}
\usepackage{xr}
\usepackage[nolist,nohyperlinks]{acronym}
\makeatletter
\renewcommand*{\AC@verridelabel}[1]{}
\makeatother

\acrodef{ai}[AI]{artificial intelligence}
\acrodef{tom}[ToM]{theory of mind}
\acrodef{llm}[LLM]{large language model}
\acrodef{mllm}[MLLM]{multimodal large language model}
\acrodef{vlm}[VLM]{vision-language model}
\acrodef{lora}[LoRA]{low-rank adaptation}
\acrodef{qa}[QA]{question answering}
\acrodef{dag}[DAG]{directed acyclic graph}
\acrodef{ood}[OOD]{Out Of Distribution}
\acrodef{ocr}[OCR]{optical character recognition}

\acrodef{ss}[SS]{step-success}
\acrodef{pa}[PA]{parallel-action rate}
\acrodef{ed}[ED]{edit distance}
\acrodef{macc}[mAcc]{mean per-class accuracy}
\acrodef{mf1}[mF1]{macro-averaged F1 score}
\acrodef{acc}[Acc]{accuracy}
\acrodef{f1}[F1]{F1 score}
\acrodef{ci}[CI]{confidence interval}
\acrodef{pp}[pp]{percentage points}

\acrodef{yaml}[YAML]{YAML Ain't Markup Language}
\acrodef{api}[API]{application programming interface}
\acrodef{cpu}[CPU]{central processing unit}
\acrodef{sha256}[SHA-256]{256-bit Secure Hash Algorithm}

\newcommand{\ModelName}{SOLPA}

\AddToHook{env/abstract/after}{\acresetall}

\newlength{\pairedscorewidth}
\newcolumntype{L}[1]{>{\raggedright\arraybackslash}p{#1}}
\newcolumntype{C}[1]{>{\centering\arraybackslash}p{#1}}
\newcolumntype{N}{C{\pairedscorewidth}}
\definecolor{gainGreen}{HTML}{318653}
\definecolor{deltaGray}{HTML}{656B73}
\definecolor{perceiverBlue}{HTML}{2054A8}
\definecolor{plannerPurple}{HTML}{5634AE}
\definecolor{rowblue}{HTML}{EAF2FB}
\newcommand{\gain}[1]{\makebox[20pt][l]{\,{\tiny\textcolor{gainGreen}{(#1)}}}}
\newcommand{\neutraldelta}[1]{\makebox[20pt][l]{\,{\tiny\textcolor{deltaGray}{(#1)}}}}
\newcommand{\deltaempty}{\makebox[20pt]{}}
\newcommand{\method}{\mbox{\ModelName}}
\newcommand{\waitaction}{\textsc{Wait}}

\newcommand{\plannerhead}{\textsc{Head}}

\newcommand{\ind}{\mathbb{1}}

%% file: sections/00_teaser.tex
\begin{minipage}{\textwidth}
\centering
\includegraphics[width=0.93\linewidth]{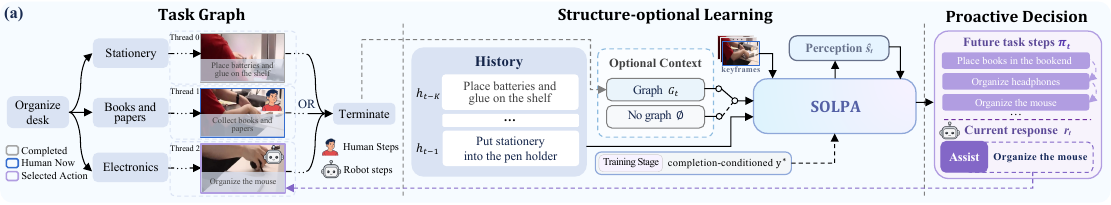}\par
\vspace{0.02cm}
\resizebox{0.93\linewidth}{!}{%
  \includegraphics[width=6.80cm]{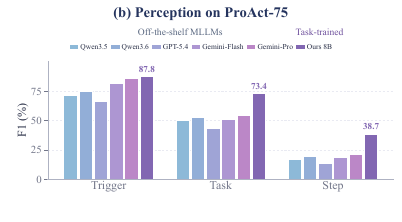}%
  \hspace{0.05cm}%
  \includegraphics[width=6.80cm]{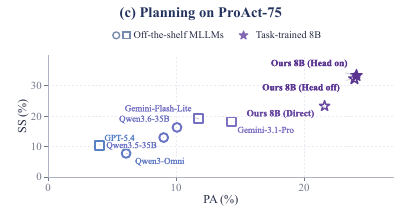}%
  \hspace{0.05cm}%
  \includegraphics[width=5.15cm]{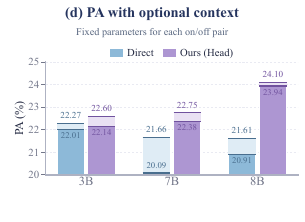}%
}
\captionof{figure}{\textbf{Structure-optional proactive assistance on ProAct-75.}
(a) The assistant can organize the mouse while the person collects books. The graph is optional at test time. (b) F1 scores for recognizing the trigger, task, and current step. (c) The scatter plot shows step success and parallel-action rate. The published Qwen3-Omni point uses a different PA denominator (as noted in \cref{tab:main}). (d) Bar tops show graph-on PA and the lines inside the bars show graph-off PA.}
\label{fig:teaser}
\end{minipage}\par\medskip

%% file: sections/00_abstract.tex
\begin{abstract}
Proactive assistants must choose useful actions without waiting for explicit requests. Helping a person complete a task requires knowing what has already been done and which unfinished steps can proceed alongside the person's current activity. Task graphs specify dependencies between steps and which steps can proceed in parallel, but may be unavailable at inference.
We introduce \ModelName{} (Structure-Optional Learning for Proactive Assistance), a video-based planning framework that learns action selection from task-graph supervision. We construct text-only completion-conditioned questions asking which action to take if another unfinished step were complete while keeping the person's current step unchanged. We recompute the answers offline using a graph-based action-selection heuristic, providing decision supervision for hypothetical progress without requiring corresponding videos. Randomly omitting graph text from planning examples while preserving their targets enables the same trained planner to operate with or without graph input.
Extensive experiments on ProAct-75 show that our $8$B system achieves $33.37\%$ step success (\acsu{ss}) and $24.10\%$ \acf{pa} using graph text, predicted current state, and annotated completed-step history, exceeding same-backbone Direct by $10.01$ and $2.49$ percentage points, respectively. With fixed parameters, it retains $32.30\%$ \ac{ss} and $23.94\%$ \ac{pa} after removing graph text and action-name constraints.
\end{abstract}

%% file: sections/01_introduction.tex
\section{Introduction}
\label{sec:intro}
While a person removes a full trash bag from a bin, an assistant can help by preparing a replacement. We study such decisions in video-based proactive assistance, where an assistant observes a person's activity through video and chooses when and how to help without waiting for an explicit request~\cite{patelchernova,vandenbroek,lu2025proactive,zhu2026proact}. This reduces the need for the person to direct each assistant action~\cite{karakikes2023effect,schlafly2024collaborative}. In the example, choosing to prepare a bag requires knowing what the person is doing and whether a replacement has already been prepared. More generally, the assistant must identify unfinished steps that can be carried out now to advance the task alongside the person's ongoing work.

A task graph supports this decision by specifying which steps depend on others and which can proceed in parallel~\cite{htmp,gombolay}. For example, ProAct-Helper searches the task graph at inference to find actions that can be carried out now, favoring those that can proceed in parallel with the person's current step~\cite{zhu2026proact}. Its action selection therefore depends on access to the corresponding task graph. We investigate whether a planner can learn from task graphs during training to choose parallel actions without graph input at inference.

Addressing this problem presents two challenges. The first is to construct action targets that reflect changes in completed work while keeping the person's current step fixed. The second is to represent these alternative completion states in a form that can train the planner without requiring corresponding videos. We introduce \method{} to address both challenges. To construct the supervision, we assume that another unfinished step is complete while keeping the person's current step and task dependencies fixed. Building on ProAct-Helper's entropy-based action-selection heuristic~\cite{zhu2026proact}, we recompute the action target offline using the full task graph under each completion assumption. We express each completion assumption as a text-only question paired with a local description of the original graph state. The recomputed action serves as the target answer. We train the same planner on these text-only questions and video-based planning examples, without requiring videos for the hypothetical states. For example, assuming that the tissue has been discarded changes the target from ``Discard tissue'' to the already feasible action ``Organize the mouse'', while the person continues arranging books (as illustrated in \cref{fig:counterfactual}). In a controlled $3$B experiment with annotated current state, these questions improve the parallel-action rate without graph input by $4.74$ percentage points over an equal-sized set of current-state questions (as reported in \cref{tab:ablation}).

To support inference without graph input, we randomly omit graph text from some ordinary planning examples during training while retaining their targets. At inference, a Perceiver predicts whether assistance is needed, the task, and the person's current step from video. A Planner uses these predictions, video, and completed-step history to select an action or wait (as illustrated in \cref{fig:method}). The same trained system uses graph text and a restriction to graph-listed action names in graph-on mode, with both removed in graph-off mode. Across $3$B, $7$B, and $8$B models on ProAct-75, graph-off lowers the parallel-action rate by only $0.16$--$0.46$ percentage points (as reported in \cref{tab:availability}). At $8$B, graph-off achieves $32.30\%$ step success and $23.94\%$ parallel-action rate, exceeding same-backbone graph-on Direct by $8.94$ and $2.33$ percentage points, respectively (as shown in \cref{tab:main,tab:availability}). Task graphs can thus guide training while remaining optional inputs for parallel action selection at inference.

Our contributions are as follows:
\begin{itemize}[leftmargin=*,topsep=3pt,itemsep=3pt,parsep=0pt,partopsep=0pt]
\item We introduce \method{} to learn proactive action selection from task-graph supervision. The trained Planner selects actions without heuristic graph search and supports inference with or without graph input. Across $3$B, $7$B, and $8$B models, removing graph text and the action-name constraint lowers the parallel-action rate by at most $0.46$ percentage points.
\item We construct completion-conditioned QA by recomputing action targets under hypothetical step completions using ProAct-Helper's entropy-based heuristic~\cite{zhu2026proact}. These text-only questions provide decision supervision without requiring videos for the hypothetical states. In a controlled $3$B experiment with annotated current state, they improve the graph-off parallel-action rate by $4.74$ percentage points over an equal-sized set of current-state questions.
\item We demonstrate improved collaborative assistance on ProAct-75 through individual decisions and simulated trajectories. With annotated state, the $8$B model saves a human step without repeating the person's next action on $34.9\%$ of simulator decision ticks, compared with $20.7\%$ for same-backbone Direct. It repeats that action on $2.8\%$ of ticks, compared with Direct's $11.9\%$.
\end{itemize}

%% file: sections/figure_method.tex
\begin{figure*}[t]
\centering
\includegraphics[width=\textwidth]{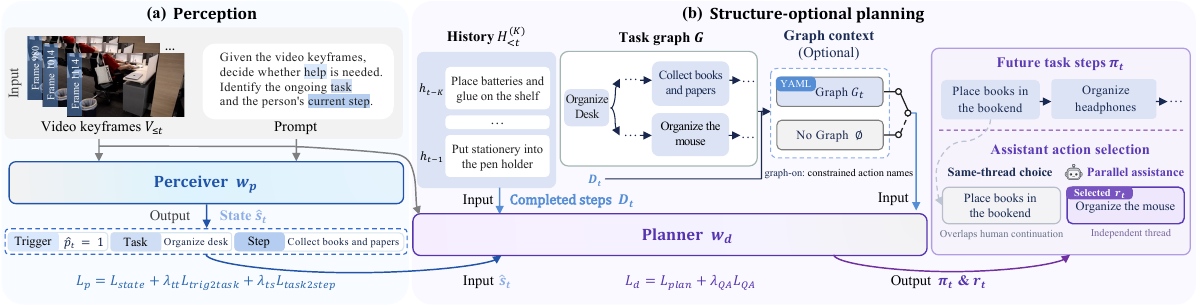}
\caption{\textbf{Overview of \method{}.}
(a) From video, the Perceiver predicts whether assistance is needed, the task, and the person's current step. (b) The Planner uses video, this state, completed-step history, and optional graph text to predict remaining task steps $\pi_t$ and its response $r_t$. Offline graph rules provide supervision for video-based planning and text-only completion-conditioned QA. The same Planner supports both modes. Graph-on supplies graph text and restricts action names to those in the full task graph. Graph-off removes both.}
\label{fig:method}
\end{figure*}

%% file: sections/02_related_work.tex
\section{Related Work}
\label{sec:related}
\paragraph{Proactive assistance and procedural understanding.}
Proactive assistants use observations to anticipate opportunities to help~\cite{koppula,patelchernova,vandenbroek,lu2025proactive}.
Identifying the person's goal and current activity is one part of this problem~\cite{machinetheoryofmind,zhu2025tom}. COIN, CrossTask, Ego-Exo4D, and Assembly101 provide annotations for recognizing tasks and steps in video~\cite{coin,crosstask,egoexo4d,assembly101}. Choosing a parallel action also requires knowing how steps depend on one another. Paprika uses procedural knowledge when training video representations~\cite{procedureaware}. KEPP retrieves plans from a graph of step transitions~\cite{kepp2024}, while ViterbiPlanNet uses a procedural knowledge graph during decoding~\cite{seminara2026viterbi}. ProAct-Helper searches the task graph to select an action at inference~\cite{zhu2026proact}. \method{} uses its action-selection heuristic offline to construct completion-conditioned training examples. The trained Planner then selects actions with optional graph input at inference.

\paragraph{Learning from privileged context.}
Privileged information available during training can guide learning without being required at inference~\cite{vapnik2009privileged,kamienny2020privileged}.
Context distillation trains a model to reproduce behavior elicited by richer context~\cite{snell2022context}. Other work trains a shared policy to act both with and without privileged inputs~\cite{penaloza2026privileged}. Here, a demonstration records only one sequence of events. The task graph lets us also label what the assistant could do if a different step had already been completed.

\paragraph{Structured planning and constrained generation.}
Explicit task representations support task and motion planning~\cite{htmp}, and affordance constraints ground language-based action selection~\cite{saycan}.
ProRAC combines language models with explicit reasoning about actions~\cite{prorac}. At the decoding stage, a model can be restricted to a set of names~\cite{genre} or to strings allowed by a grammar~\cite{beurerkellner2024guiding,park2025grammar}. Our graph-on decoder uses a list of action names. An action can appear on that list even if its prerequisites are still unmet. The Planner must use task progress to choose among the names. Inspired by dropout~\cite{dropout,kamienny2020privileged}, we omit graph text from some training examples so that we can also evaluate the Planner without the graph or its action list.

%% file: sections/04_method.tex
\input{sections/figure_completion_qa}

\section{Method}
\label{sec:method}

\subsection{Preliminaries}
\label{sec:problem}
An assistant observes a person's activity through video and chooses how to advance their shared task. At decision point $t$, its goal is to select an unfinished step that can be carried out now, or return \waitaction{}. The assistant outputs the selected step's name. The choice depends on the person's current step, completed work, and dependencies between steps.

A task graph records which steps must be complete before another can start. For each task, we use its annotated directed acyclic graph $G$ from ProAct-75~\cite{zhu2026proact}. Executable nodes name actions, while structural nodes mark task boundaries or group steps. Directed edges specify prerequisites. Each node has an AND or OR prerequisite condition. AND requires all predecessor nodes to be complete, whereas OR requires at least one. An unfinished action is \emph{feasible} when these conditions hold.

We follow ProAct-Helper's division of each graph into execution \emph{threads}. These are branches within a task that can advance independently, such as organizing books and electronics in a desk task. An action on a thread different from the person's current thread must still satisfy its prerequisites.

The person's current step does not specify all completed work. For example, seeing the person arrange books does not reveal whether the mouse has already been organized. Let $D_t$ be the set of completed steps and $H_{<t}^{(K)}$ their recent history, ordered by completion time and limited to $K$ steps. Our action-selection model, the Planner, receives this recent history. Benchmark annotations supply the completed-step history in the main evaluation.

Before training, fixed rules use the full graph $G$ to compute training targets. When graph input is provided, the Planner reads a local text description $G_t$ built around the person's current step using $D_t$. This \emph{graph text} includes the task and current-step names, local nodes with status labels, and dependency edges. Feasible actions may lie outside this local view. The text format is detailed in \cref{app:literacy,app:graph-representation}.

\subsection{Learning collaborative action selection}
\label{sec:history}
\method{} uses two vision-language models. The Perceiver estimates the current state from video, and the Planner selects the assistant's action (as illustrated in \cref{fig:method}). The Planner learns from video-based planning examples and auxiliary question-answering (QA) examples about hypothetical step completion. Fixed graph rules generate their targets offline. At inference, the Planner generates the action directly.

The current state $s_t=(p_t,z_t^{\mathrm{task}},z_t^{\mathrm{step}})$ contains the trigger, task identity, and person's current step, respectively. The trigger is $1$ when assistance is needed and $0$ otherwise. The Perceiver, with parameters $w_p$, estimates this state as $\hat{s}_t$ from video frames $V_{\leq t}$ observed up to $t$.

For $p_t=1$, the Planner $Q_{w_d}$, with parameters $w_d$, receives the video, current state, recent history, and optional graph text $C_t\in\{G_t,\varnothing\}$, where $\varnothing$ means no graph text. We denote this complete input by $x_t=(V_{\leq t},s_t,H_{<t}^{(K)},C_t)$. The Planner generates an ordered sequence $\pi_t$ of remaining steps for the shared task, followed by its response $r_t$, which is an action name or \waitaction{}.
\begin{equation}
(\pi_t,r_t)=Q_{w_d}(x_t).
\label{eq:structure_modes}
\end{equation}

Stars denote annotated states and training targets. For ordinary planning, ProAct-75's graph manager, a rule-based program, orders the remaining steps into $\pi_t^*$, ending in ``Terminate'' to mark task completion. When this ordering is unavailable, we use the annotated future human-step sequence. We retain the precomputed action labels $r_t^*$ from graph-based planning rules. These rules rank feasible actions in the annotated sequence, using feasible actions from the full graph when that sequence provides none. This label can name an action on the person's or another thread, or be \waitaction{}. These targets stay fixed when graph text or QA is omitted (\cref{app:counterfactual}).

During training, the state in $x_t$ is the annotated state $s_t^*$. The target output is the step sequence $\pi_t^*$ followed by the response $r_t^*$. Let $\ell_w(y\mid x)$ be the mean negative log-likelihood over the tokens of target $y$, given input $x$ and model parameters $w$. The planning loss is
\begin{equation}
\mathcal{L}_{\mathrm{plan}}=\ell_{w_d}((\pi_t^*,r_t^*)\mid x_t).
\label{eq:planning_loss}
\end{equation}

\subsection{Learning from hypothetical step completion}
\label{sec:qa}
Ordinary examples supervise decisions at observed states and may select actions on the person's thread. We add \emph{completion-conditioned} questions to train choices on other threads after hypothetical progress. Each asks which action to take if another unfinished step were complete while the person's current step remained unchanged. These questions require no videos for the hypothetical states.

An offline program selects an unfinished step $u$ other than the person's current step. It first considers feasible steps on other threads, then other feasible steps, and finally any remaining step. The question $q_t(u)$ assumes $u$ is complete. The assumed completed-step set is $D'_t=D_t\cup\{u\}$, with the person's step and task dependencies unchanged. Using the annotated current state and the full graph, a fixed rule-based selector $A_G$ computes the target answer $y_{t,u}^*$ as
\begin{equation}
y_{t,u}^*=A_G(D'_t,z_t^{\mathrm{step}}).
\label{eq:qa}
\end{equation}
The selector retains actions feasible under $D'_t$ on threads other than the person's current thread. It ranks them using ProAct-Helper's thread-mixing entropy heuristic~\cite{zhu2026proact}, which discourages mixing the person's and assistant's work within a thread. The lowest-scoring action becomes the answer $y_{t,u}^*$, or \waitaction{} if no action remains. Selection of $u$, entropy scoring, and tie-breaking are detailed in \cref{app:counterfactual}.

For example, while the person arranges books, the question asks which action to take on another thread if ``Discard tissue'' is complete. The selector excludes that action and chooses ``Organize the mouse'', which was already feasible (as illustrated in \cref{fig:counterfactual}). Here, tissue disposal is the assumed completion $u$, and mouse organization is the answer $y_{t,u}^*$.

For each QA example, the Planner receives the completion question $q_t(u)$ and the local graph text $G_t^{\mathrm{QA}}$ describing the original state. The explicit list of cross-thread actions is omitted. The target answer is computed by $A_G$ from the full task graph using the assumed completed-step set $D'_t$. The Planner's QA loss is
\begin{equation}
\mathcal{L}_{\mathrm{QA}}=\ell_{w_d}(y_{t,u}^*\mid q_t(u),G_t^{\mathrm{QA}}).
\label{eq:qa_loss}
\end{equation}

\input{sections/05_main_table}

\subsection{Task graphs as optional inputs}
\label{sec:graph}
We train the Planner to operate without graph input by randomly omitting graph text from ordinary planning examples where assistance is needed and graph text is available. With omission probability $d$, its graph input is
\begin{equation}
C_t=\begin{cases}
G_t,&\text{with probability }1-d,\\
\varnothing,&\text{with probability }d.
\end{cases}
\label{eq:dropout}
\end{equation}
This graph-context dropout preserves the video, state, history, and targets. All QA examples retain graph text.

At inference, \emph{graph-on} supplies $G_t$ and restricts action generation to names in the full task graph $G$, plus \waitaction{}~\cite{genre}. This action-name vocabulary includes steps whose prerequisites are unmet, so the constraint does not ensure feasibility. \emph{Graph-off} removes both graph text and the action-name constraint. Both modes use the same model parameters, video, current state, and completed-step history. Decoding details appear in \cref{app:decoding}.

\input{sections/05_training_tables}

\subsection{Training objectives and inference}
\label{sec:training}
We optimize the Perceiver and Planner separately. The state prediction loss is $\mathcal{L}_{\mathrm{state}}=\ell_{w_p}(s_t^*\mid V_{\leq t})$. We retain ProAct-Helper's hierarchical binding losses~\cite{zhu2026proact}. The terms $\mathcal{L}_{\mathrm{trig2task}}$ and $\mathcal{L}_{\mathrm{task2step}}$ align trigger and task representations, and task and step representations, respectively (\cref{app:losses}). With weights $\lambda_{\mathrm{tt}}$ and $\lambda_{\mathrm{ts}}$ for these two terms, the total Perceiver loss is
\begin{equation}
\mathcal{L}_{p}=\mathcal{L}_{\mathrm{state}}+\lambda_{\mathrm{tt}}\mathcal{L}_{\mathrm{trig2task}}+\lambda_{\mathrm{ts}}\mathcal{L}_{\mathrm{task2step}}.
\label{eq:perception_total_loss}
\end{equation}
For the Planner, each planning batch is paired with a batch of completion-conditioned questions. We average the two losses separately and use $\lambda_{\mathrm{QA}}$ to weight the QA loss. The total Planner loss is
\begin{equation}
\mathcal{L}_{d}=\mathcal{L}_{\mathrm{plan}}+\lambda_{\mathrm{QA}}\mathcal{L}_{\mathrm{QA}}.
\label{eq:planner_total_loss}
\end{equation}
The no-QA ablation omits $\mathcal{L}_{\mathrm{QA}}$. At inference, the Perceiver supplies $s_t=\hat{s}_t$. If $p_t=0$, the system returns \waitaction{}. Otherwise, the Planner generates the remaining-step sequence $\pi_t$ followed by its response $r_t$, so action selection can use that predicted sequence. It does not call $A_G$ or answer auxiliary questions. To evaluate planning with accurate current state, we instead supply $s_t^*$. Prompts and outputs are in \cref{app:prompts}.

%% file: sections/figure_completion_qa.tex
\begin{figure*}[t]
\centering
\includegraphics[width=\textwidth]{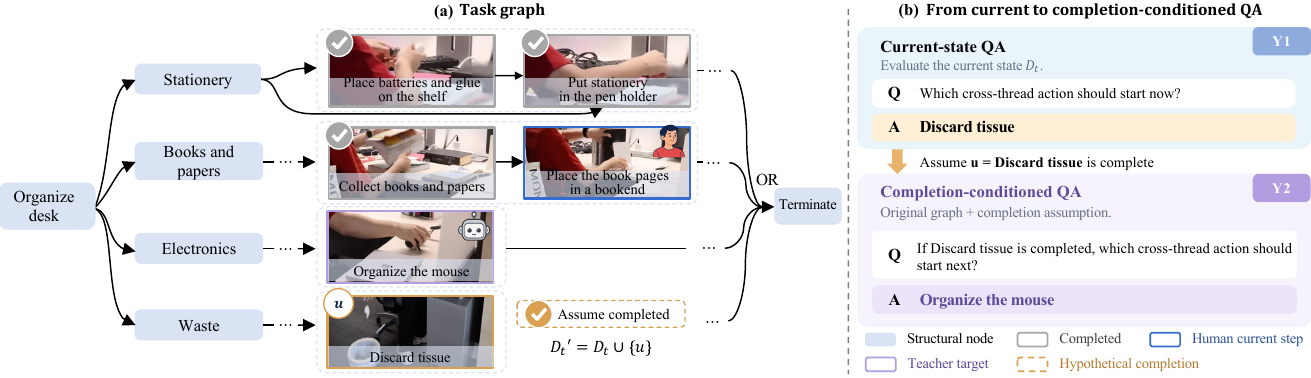}
\caption{\textbf{Action selection under hypothetical step completion in Organize Desk.}
(a) The person is placing books in a bookend. The tissue photo is from a separate recording. (b) Asked which action to take now (Y1), the graph rule selects ``Discard tissue''. Asked what to do if the tissue has already been discarded (Y2), it selects ``Organize the mouse''. The person's step stays fixed, and the mouse action was already feasible.}
\label{fig:counterfactual}
\end{figure*}

%% file: sections/05_main_table.tex
\begin{table*}[t]
\centering
\caption{\textbf{Main results on ProAct-75.} Shading and $\dagger$ identify our evaluations of model-decoded actions. The other rows report published results. Direct and \plannerhead{} use graph-on inference. For PA, we divide by all scored decisions, while published scores divide by effective non-wait actions. ProAct-Helper$^{\ddagger}$ uses graph search to select actions for SS and PA. \plannerhead{} receives predicted current state and annotated completed-step history. Bold/underline mark the best/second-best shaded scores.}
\label{tab:main}
\footnotesize
\setlength{\tabcolsep}{2.0pt}
\resizebox{\textwidth}{!}{%
\begin{tabular}{@{}l cccc cccc cccc ccc@{}}
\toprule
& \multicolumn{4}{c}{Trigger (\%)} & \multicolumn{4}{c}{Task (\%)}
& \multicolumn{4}{c}{Step (\%)} & \multicolumn{3}{c}{Planning} \\
\cmidrule(lr){2-5}\cmidrule(lr){6-9}\cmidrule(lr){10-13}\cmidrule(lr){14-16}
Base Model & \acs*{macc} & \acs*{mf1} & \acs*{acc} & \acs*{f1} & \acs*{macc} & \acs*{mf1} & \acs*{acc} & \acs*{f1}
& \acs*{macc} & \acs*{mf1} & \acs*{acc} & \acs*{f1} & \acs*{ed}\,$\downarrow$ & \acs*{ss} (\%)\,$\uparrow$ & \acs*{pa} (\%)\,$\uparrow$ \\
\midrule
\multicolumn{16}{c}{\textit{Open-Source \acsp*{mllm}}} \\\midrule
Qwen3-VL-30B-A3B-Instruct & 51.61 & 66.25 & 73.50 & 81.89 & 22.80 & 31.70 & 34.66 & 51.48 & 6.67 & 9.44 & 8.53 & 15.72 & 4.77 & 1.30 & 0.09 \\
Qwen3-Omni-30B & 46.86 & 63.35 & 65.07 & 71.30 & 18.96 & 26.87 & 17.55 & 29.87 & 3.72 & 5.42 & 4.48 & 8.58 & 4.64 & 7.80 & 6.09 \\
Qwen2.5-VL-32B-Instruct & 45.72 & 62.36 & 63.77 & 69.64 & 16.62 & 23.96 & 29.45 & 45.50 & 4.04 & 6.04 & 6.14 & 11.57 & 4.72 & 3.80 & 3.71 \\
Qwen2.5-VL-3B-Instruct & 42.33 & 54.94 & 69.55 & 80.59 & 12.53 & 18.92 & 23.18 & 37.64 & 1.46 & 2.42 & 3.06 & 5.95 & 4.74 & 3.40 & 4.23 \\
Qwen3.5-35B-A3B$^{\dagger}$ & 44.23 & 60.51 & 63.44 & 71.26 & 11.14 & 16.03 & 33.80 & 50.53 & 2.89 & 4.82 & 9.31 & 17.04 & 4.72 & 13.01 & 9.03 \\
Qwen3.6-35B-A3B$^{\dagger}$ & 47.81 & 63.70 & 67.44 & 75.35 & 12.03 & 17.24 & 35.74 & 52.65 & 3.90 & 6.32 & 10.67 & 19.28 & 4.71 & 16.34 & 10.07 \\
\midrule
\multicolumn{16}{c}{\textit{Closed-Source \acsp*{mllm}}} \\\midrule
Qwen3-VL-Flash & 54.73 & 70.35 & 72.06 & 77.48 & 17.36 & 24.84 & 17.91 & 30.37 & 3.70 & 5.51 & 2.94 & 5.72 & 4.76 & 4.60 & 2.46 \\
Qwen3-VL-Plus & 51.52 & 67.39 & 69.89 & 76.41 & 14.88 & 21.52 & 17.39 & 29.63 & 5.14 & 7.38 & 4.66 & 8.91 & 4.71 & 4.50 & 3.10 \\
GPT-4o & 30.59 & 46.70 & 47.11 & 51.38 & 16.67 & 24.90 & 20.27 & 33.71 & 4.02 & 6.05 & 8.70 & 16.00 & 4.64 & 2.60 & 0.77 \\
GPT-5.4$^{\dagger}$ & 41.52 & 58.21 & 59.81 & 66.37 & 10.21 & 14.91 & 27.65 & 43.32 & 2.17 & 3.58 & 7.37 & 13.72 & 4.74 & 10.52 & 3.99 \\
Gemini-2.5-Flash & 49.73 & 64.24 & 72.52 & 81.44 & 21.78 & 30.66 & 31.14 & 47.49 & 6.97 & 10.12 & 9.42 & 17.21 & 4.70 & 6.20 & 2.55 \\
Gemini-2.5-Pro & 42.89 & 55.94 & 69.31 & 80.21 & 22.95 & 32.39 & 35.23 & 52.11 & 8.69 & 12.31 & 11.99 & 21.41 & 4.70 & 12.00 & 3.83 \\
Gemini-3.1-Flash-Lite$^{\dagger}$ & 45.16 & 58.25 & 71.73 & 81.97 & 12.14 & 17.31 & 33.94 & 50.68 & 3.42 & 5.62 & 10.51 & 19.02 & 4.75 & 19.16 & 11.78 \\
Gemini-3.1-Pro-Preview$^{\dagger}$ & 47.94 & 60.05 & 76.70 & 85.84 & 14.75 & 20.90 & 37.54 & 54.59 & 5.27 & 8.51 & 12.16 & 21.68 & 4.72 & 18.14 & 14.33 \\
\midrule
\multicolumn{16}{c}{\textit{Based on Qwen2.5-VL-3B-Instruct}} \\\midrule
ProAct-Helper$^{\ddagger}$ & 61.50 & 75.38 & 79.32 & 85.23 & 28.33 & 36.72 & 51.03 & 67.58 & 7.61 & 10.67 & 18.68 & 31.49 & 3.96 & 36.60$^{\ddagger}$ & 17.44$^{\ddagger}$ \\
\rowcolor{rowblue}\method{} (Direct) & 53.00 & 66.76 & 76.87 & 85.09 & 20.82 & 27.37 & 54.82 & 70.81 & 2.99 & 4.67 & 16.93 & 28.96 & 4.00 & 28.00 & 22.27 \\
\rowcolor{rowblue}\method{} (\plannerhead) & \underline{64.68} & \underline{77.94} & 81.33 & 86.59 & \underline{36.62} & \underline{46.79} & 53.50 & 69.70 & \underline{8.94} & \underline{12.42} & 20.14 & 33.53 & \underline{3.85} & 30.37 & 22.60 \\
\midrule
\multicolumn{16}{c}{\textit{Based on Qwen2.5-VL-7B-Instruct}} \\\midrule
ProAct-Helper$^{\ddagger}$ & 62.90 & 76.56 & 80.08 & 85.65 & 27.07 & 34.79 & 52.91 & 69.20 & 8.25 & 11.56 & 19.85 & 33.13 & 3.90 & 36.10$^{\ddagger}$ & 19.41$^{\ddagger}$ \\
\rowcolor{rowblue}\method{} (Direct) & 64.29 & 77.56 & \underline{81.42} & \underline{86.87} & 19.80 & 26.11 & \underline{56.92} & \underline{72.55} & 3.52 & 5.46 & 14.55 & 25.41 & 3.91 & 28.90 & 21.66 \\
\rowcolor{rowblue}\method{} (\plannerhead) & 64.43 & 77.76 & 81.08 & 86.36 & \textbf{39.25} & \textbf{49.78} & 53.94 & 70.08 & \textbf{10.05} & \textbf{13.81} & \underline{21.77} & \underline{35.75} & 3.86 & \underline{30.82} & \underline{22.75} \\
\midrule
\multicolumn{16}{c}{\textit{Based on Qwen3-VL-8B-Instruct}} \\\midrule
\rowcolor{rowblue}\method{} (Direct) & 54.78 & 69.51 & 74.96 & 82.40 & 21.45 & 29.05 & 53.37 & 69.60 & 3.41 & 5.30 & 16.78 & 28.73 & 4.06 & 23.36 & 21.61 \\
\rowcolor{rowblue}\method{} (\plannerhead) & \textbf{65.41} & \textbf{78.35} & \textbf{82.49} & \textbf{87.82} & 21.94 & 28.51 & \textbf{58.00} & \textbf{73.42} & 7.10 & 10.66 & \textbf{23.98} & \textbf{38.69} & \textbf{3.80} & \textbf{33.37} & \textbf{24.10} \\
\bottomrule
\end{tabular}%
}
\end{table*}

%% file: sections/05_training_tables.tex
\begin{table*}[t]
\centering
\caption{\textbf{Optional task structure.} Each graph-on/off pair uses fixed model parameters. Graph-off removes graph text and the action-name constraint. \plannerhead{} retains the same predicted current state and annotated completed-step history. SS and PA are percentages. Parentheses give off $-$ on.}
\label{tab:availability}
\small
\setlength{\tabcolsep}{3pt}
\renewcommand{\arraystretch}{1.08}
\begin{tabular*}{\textwidth}{@{}c@{\extracolsep{\fill}}lcccccc@{}}
\toprule
& & \multicolumn{3}{c}{Graph-on} & \multicolumn{3}{c}{Graph-off}\\
\cmidrule(lr){3-5}\cmidrule(lr){6-8}
Scale & Method & \acs*{ss} $\uparrow$ & \acs*{pa} $\uparrow$ & \acs*{ed} $\downarrow$ & \acs*{ss} $\uparrow$ & \acs*{pa} $\uparrow$ & \acs*{ed} $\downarrow$\\
\midrule
\multirow{2}{*}{$3$B} & Direct & 28.00 & 22.27 & 4.00 & 25.80\neutraldelta{-2.20} & 22.01\neutraldelta{-0.26} & 4.13\neutraldelta{+0.13}\\
& \plannerhead{} & 30.37 & 22.60 & 3.85 & 31.05\gain{+0.68} & 22.14\neutraldelta{-0.46} & 3.85\neutraldelta{0.00}\\
\midrule
\multirow{2}{*}{$7$B} & Direct & 28.90 & 21.66 & 3.91 & 23.38\neutraldelta{-5.52} & 20.09\neutraldelta{-1.57} & 4.00\neutraldelta{+0.09}\\
& \plannerhead{} & 30.82 & 22.75 & 3.86 & \underline{32.31}\gain{+1.49} & 22.38\neutraldelta{-0.37} & 3.84\gain{-0.02}\\
\midrule
\multirow{2}{*}{$8$B} & Direct & 23.36 & 21.61 & 4.06 & 16.88\neutraldelta{-6.48} & 20.91\neutraldelta{-0.70} & 4.41\neutraldelta{+0.35}\\
& \plannerhead{} & \textbf{33.37} & \textbf{24.10} & \textbf{3.80} & 32.30\neutraldelta{-1.07} & \underline{23.94}\neutraldelta{-0.16} & \underline{3.82}\neutraldelta{+0.02}\\
\bottomrule
\end{tabular*}
\end{table*}

\begin{table}[t]
\centering
\caption{\textbf{Training ablation.} All $3$B runs receive annotated current state. H adds completed-step history and G adds optional graph text. Y1 asks about the current state. Y2 asks about a hypothetical completion.}
\label{tab:ablation}
\footnotesize
\setlength{\tabcolsep}{1pt}
\renewcommand{\arraystretch}{1.12}
\begin{tabularx}{\linewidth}{*{2}{>{\hsize=.7\hsize\linewidth=\hsize\centering\arraybackslash}X}*{6}{>{\hsize=1.1\hsize\linewidth=\hsize\centering\arraybackslash}X}}
\toprule
\multicolumn{4}{c}{Methods} & \multicolumn{2}{c}{Graph-on (\%)} & \multicolumn{2}{c}{Graph-off (\%)}\\
\cmidrule(lr){1-4}\cmidrule(lr){5-6}\cmidrule(lr){7-8}
H & G & QA\,(Y1) & QA\,(Y2) & \acs*{ss} $\uparrow$ & \acs*{pa} $\uparrow$ & \acs*{ss} $\uparrow$ & \acs*{pa} $\uparrow$\\
\midrule
-- & -- & -- & -- & -- & -- & 26.45 & 16.42\\
$\checkmark$ & -- & -- & -- & -- & -- & 29.47 & 18.48\\
\midrule
$\checkmark$ & $\checkmark$ & -- & -- & \underline{35.20} & 22.51 & \underline{32.79} & 21.34\\
\midrule
$\checkmark$ & $\checkmark$ & $\checkmark$ & -- & 30.97 & \underline{23.16} & 32.18 & \underline{21.54}\\
\rowcolor{rowblue}$\checkmark$ & $\checkmark$ & -- & $\checkmark$ & \textbf{36.50} & \textbf{26.35} & \textbf{38.26} & \textbf{26.28}\\
\bottomrule
\end{tabularx}
\end{table}

%% file: sections/05_experiments.tex
\section{Experiments}
\label{sec:experiments}
\subsection{Evaluation setup}
\label{sec:setup}
\paragraph{Benchmark.}
We evaluate on ProAct-75~\cite{zhu2026proact}, which provides $4{,}074$ training and $1{,}309$ test videos. Unless otherwise stated, we use its best-view split with $1{,}905$ training and $516$ test videos. We evaluate individual assistance decisions and complete simulated trajectories. In the main evaluation, our Planner receives current-state predictions from video and annotated completed-step history. The training ablations instead supply annotated current state to isolate planning from perception errors, using a fixed, task-stratified training subset for the $3$B Planner.

\paragraph{Models and inference settings.}
We compare Direct and \plannerhead{} with ProAct-Helper and off-the-shelf \acp{mllm}. Direct jointly predicts current state, remaining steps, and assistant action in one model. Our two-stage system, \plannerhead{}, uses a Perceiver to estimate current state and a Planner to select actions. Graph-on supplies graph text and restricts action names to those in the task graph. Graph-off removes both. Direct uses video alone in graph-off mode. In graph-on mode, a positive trigger initiates a second pass with graph text, the action-name constraint, and annotated completed-step history. Each graph-mode pair uses the same model parameters. For \plannerhead{}, state predictions and annotated history remain fixed across graph modes. Off-the-shelf models receive no task-specific training or in-context video demonstrations.

\paragraph{Metrics.}
For perception, we report \acf{acc}, \acs{f1}, \acf{macc}, and \acf{mf1}. Task and step \ac{acc} use pooled Jaccard counts, whereas trigger \ac{acc} is the fraction of correct decisions. The macro metrics average class-level Jaccard and F1 scores, respectively, giving each class equal weight (\cref{app:metric-definitions}).

For single decisions, \acf{ss} measures the fraction that select a feasible action from the reference remaining-step set. \Acf{pa} measures the fraction that select a feasible action on a different thread from the annotated current step. Both use all scored decisions as the denominator, including waits. Higher PA need not imply higher SS. Published ProAct-75 PA instead uses effective non-wait actions as its denominator~\cite{zhu2026proact}. We compare PA only under the same denominator. \Acf{ed} compares predicted and reference remaining-step sequences, with lower values indicating better agreement.

\paragraph{Implementation details.}
The $3$B/$7$B models use Qwen2.5-VL~\cite{qwen25vl}, and the $8$B model uses Qwen3-VL~\cite{qwen3vl}. The \plannerhead{} Planner uses rank-$32$ \ac{lora}~\cite{lora} for $10$ epochs at a learning rate of $2\times10^{-5}$. We retain the latest $K=12$ completed steps, omit graph text with probability $d=0.7$, and weight the QA loss by $\lambda_{\mathrm{QA}}=0.10$. The QA-pool ratio of $0.06$ controls pool size. Each planning minibatch has a corresponding QA batch. Inference is greedy, with no random graph omission. Full parameters and paired ablation intervals appear in \cref{app:setup,app:ablation-statistics}.

\begin{figure*}[t]
\centering
\includegraphics[width=\textwidth,trim=0 8pt 0 0,clip]{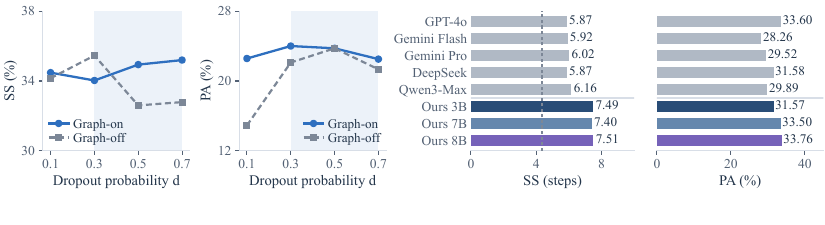}\\[-10pt]
\makebox[\textwidth][l]{%
  \hspace*{0.141\textwidth}\makebox[0pt][c]{\scriptsize\textbf{(a) Graph dropout (SS)}}%
  \hspace*{0.238\textwidth}\makebox[0pt][c]{\scriptsize\textbf{(b) Graph dropout (PA)}}%
  \hspace*{0.291\textwidth}\makebox[0pt][c]{\scriptsize\textbf{(c) Trajectory SS}}%
  \hspace*{0.227\textwidth}\makebox[0pt][c]{\scriptsize\textbf{(d) Trajectory PA}}%
}
\caption{\textbf{Training sensitivity and closed-loop assistance.} (a,b) vary graph dropout before adding completion supervision. Shading marks $0.3\leq d\leq0.7$. (c,d) use the same $257$ simulated videos. The vertical dashed line in (c) marks the no-robot score of $4.36$ steps.}
\label{fig:results}
\end{figure*}

\subsection{Perception and planning performance}
\label{sec:performance}

We first compare action selection with graph input and predicted current state (as reported in \cref{tab:main}). At $8$B, \plannerhead{} raises \ac{ss} from Direct's $23.36\%$ to $33.37\%$ and \ac{pa} from $21.61\%$ to $24.10\%$. It also improves both rates and lowers remaining-step sequence \ac{ed} at $3$B and $7$B. These results evaluate the complete two-stage system with annotated completed-step history. We examine the effect of QA separately under matched training settings, as reported in \cref{tab:ablation}. The newly evaluated closed-source models reach at most $14.33\%$ \ac{pa}.

Published ProAct-Helper scores higher in \ac{ss} at $3$B ($36.60\%$ vs.\ $30.37\%$) and $7$B ($36.10\%$ vs.\ $30.82\%$). It selects actions through graph search with feasibility filtering and entropy ranking~\cite{zhu2026proact}, whereas \plannerhead{} generates its action directly. For perception, \plannerhead{} improves task and step \ac{macc} over ProAct-Helper at both sizes. Direct has higher pooled task \ac{acc} at these two sizes. Among the evaluated configurations, our $7$B model leads in macro step F1 and $8$B in aggregate step F1. The $8$B configuration changes both model size and backbone family.

On the released split, $18$ test videos share source recordings with training. Excluding them without retraining leaves $498$ videos, on which the $3$B graph-on checkpoint scores $30.22\%$ \ac{ss} and $21.91\%$ \ac{pa} (\cref{app:split-check}).

\subsection{Effects of structure-supervised training}
\label{sec:ablation}

We separate the effects of completed-step history, graph text, and auxiliary QA (as reported in \cref{tab:ablation}). Every row retains the same graph-derived planning targets from \cref{sec:history}. Adding history (H) raises graph-off \ac{ss} from $26.45$ to $29.47$ and \ac{pa} from $16.42$ to $18.48$. Adding graph text with graph-context dropout (G) further raises these scores to $32.79$ and $21.34$, even without graph input at inference.

The last two rows hold auxiliary pool size and training settings fixed to test the content of QA supervision. Replacing current-state QA (Y1) with completion-conditioned QA (Y2) raises \ac{ss} by $5.53$ and $6.08$ percentage points in graph-on and graph-off modes, respectively. The corresponding \ac{pa} gains are $3.19$ and $4.74$ points. Under matched data budgets and training settings, completion-conditioned QA improves both \ac{ss} and \ac{pa} over current-state QA in both graph modes.

Against H+G alone, Y1 raises graph-on/off \ac{pa} by $0.65$/$0.20$ percentage points but lowers \ac{ss} by $4.23$/$0.61$ points. Y2 raises \ac{pa} by $3.84$ and $4.94$ points, with paired video-bootstrap $95\%$ intervals of $[0.99,6.64]$ and $[1.06,10.95]$. Its graph-off \ac{ss} gain is $5.47$ points, with an interval of $[-0.27,10.62]$. These intervals resample videos with checkpoints fixed and compare Y2 with H+G (\cref{app:ablation-statistics}).

In H+G runs without auxiliary QA, graph-off \ac{ss} peaks at $d=0.3$ and \ac{pa} at $d=0.5$ (as shown in \cref{fig:results}(a,b) and detailed in \cref{app:dropout}). Increasing graph omission therefore does not improve both metrics monotonically.

\input{sections/figure_diagnostics}

\subsection{Planning with optional task graphs}
\label{sec:availability}
With model parameters fixed, removing graph text and the action-name constraint reduces \plannerhead{} \ac{pa} by $0.46$, $0.37$, and $0.16$ percentage points at $3$B, $7$B, and $8$B (as reported in \cref{tab:availability}). Graph-off \ac{pa} ranges from $22.14\%$ to $23.94\%$. \Ac{ss} rises at $3$B and $7$B and falls $1.07$ points at $8$B. Direct's \ac{ss} decreases by $2.20$, $5.52$, and $6.48$ points, respectively, under its graph-off configuration. \plannerhead{} achieves higher \ac{ss} and \ac{pa} than same-backbone Direct under both reported configurations.

At $8$B, correcting current-state errors improves \ac{ss} more than retaining graph input. Replacing the Perceiver's prediction with annotated current state raises graph-off \ac{ss} from $32.30\%$ to $42.03\%$ and \ac{pa} from $23.94\%$ to $26.49\%$. Graph-on improves as well (as reported in \cref{tab:qwen3vl8b-context}). Both settings retain annotated completed-step history.

\subsection{Closed-loop assistance}
\label{sec:simulation}
We evaluate complete simulated tasks on the same $257$ videos (as shown in \cref{fig:results}(c,d)). The ProAct-75 simulator supplies annotated current state and applies the same feasibility, alignment, and tie-breaking rules to each method. Trajectory \ac{ss} is the mean difference between the reference remaining-step count and the number of human actions executed in simulation. Trajectory \ac{pa} is the proportion of effective actions on a thread different from the person's most recent one. At $8$B, \method{} achieves a trajectory \ac{ss} score of $7.51$ steps, exceeding the no-robot baseline of $4.36$ by $3.15$ steps and the strongest off-the-shelf \ac{llm} score of $6.16$ by $1.35$ steps. Across all three configurations, \method{} scores $7.40$--$7.51$ steps. Oracle selectors with access to the human trajectory score $9.87$.

Trajectory \ac{pa} ranges from $31.57$ to $33.76\%$ for \method{} and from $28.26$ to $33.60\%$ for the \acp{llm}. The $8$B model and GPT-4o differ by $0.16$ percentage points. The simulator also permits the assistant to repeat the person's next action. We distinguish such mirrored actions from non-mirroring contributions in \cref{sec:failure-analysis}.

\subsection{Viewpoint and task shifts}
\label{sec:ood-analysis}
We test the $8$B system on non-best camera views from the self-collected and Ego-Exo4D portions of ProAct-75. Task and step recognition remain difficult (as shown in \cref{fig:diagnostics}(a)). For planning, we supply annotated current state to remove these recognition errors. Pooled \ac{pa} is $41.38\%$ without graph input and $42.33\%$ with it. The corresponding \ac{ss} scores are $18.63\%$ and $16.77\%$ (as plotted in \cref{fig:diagnostics}(b)).

A separate $3$B experiment excludes ten task categories from both video and QA training to test action selection on unseen task identities (\cref{app:task-ood}). All conditions use annotated current state and omit completed-step history. We first remove graph text while retaining the task-specific action-name constraint. This changes \ac{ss} from $29.26\%$ to $26.94\%$ and \ac{pa} from $25.15\%$ to $24.44\%$. Removing both graph text and the constraint yields $26.86\%$ \ac{ss} and $23.00\%$ \ac{pa}, decreases of $0.08$ and $1.44$ percentage points from removing text alone. This graph-off condition reports an invalid action-name rate of $16.40\%$.

\subsection{Where assistance fails}
\label{sec:failure-analysis}
The $8$B system makes an incorrect trigger decision on $17.51\%$ of its retained video windows, versus $25.04\%$ for Direct. Trigger, task, and step are jointly correct on $26.74\%$ of its windows and $19.78\%$ of Direct's (as shown in \cref{fig:diagnostics}(c)).

We separate mirrored actions from other simulator outcomes (as summarized in \cref{fig:diagnostics}(d)). These shares use all decision ticks, including waits, whereas trajectory \ac{pa} uses only effective actions. In the $257$-video simulator, \method{} saves a human step without mirroring on $34.9\%$ of ticks, versus $20.7\%$ for Direct. It mirrors the next action on $2.8\%$, versus Direct's $11.9\%$. Same and Cross count non-mirroring contributions on and outside the person's thread, respectively. Thus, \plannerhead{} more often advances the task without duplicating the person's next action. Off-plan actions are task-legal but outside the remaining-step set. The \ac{llm} baselines are restricted to remaining steps, precluding off-plan outputs (\cref{app:diagnostic-definitions}).

%% file: sections/figure_diagnostics.tex
\begin{figure*}[t]
\centering
\begin{minipage}[t]{0.25\textwidth}
\vspace{0pt}\centering
\includegraphics[width=\linewidth]{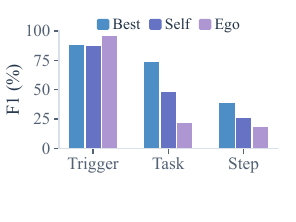}\\[-6pt]
{\scriptsize\textbf{(a) OOD perception}}
\end{minipage}%
\begin{minipage}[t]{0.25\textwidth}
\vspace{0pt}\centering
\includegraphics[width=\linewidth]{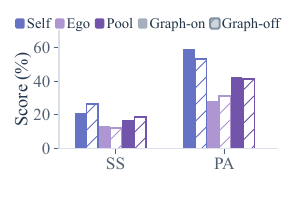}\\[-6pt]
{\scriptsize\textbf{(b) OOD planning}}
\end{minipage}%
\begin{minipage}[t]{0.25\textwidth}
\vspace{0pt}\centering
\includegraphics[width=\linewidth]{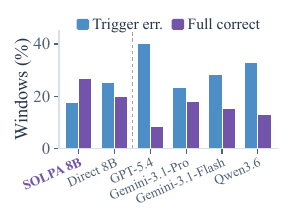}\\[-6pt]
{\scriptsize\textbf{(c) Perception errors}}
\end{minipage}%
\begin{minipage}[t]{0.25\textwidth}
\vspace{0pt}\centering
\includegraphics[width=\linewidth]{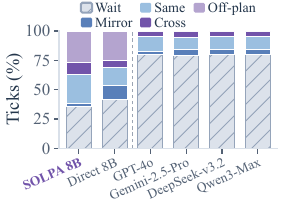}\\[-6pt]
{\scriptsize\textbf{(d) Decision outcomes}}
\end{minipage}
\caption{\textbf{Viewpoint shifts and failure modes.} (a) compares F1 for best and non-best views. (b) compares step-success (SS) and parallel-action rate (PA) with annotated state and graph input on or off. (c) uses each model's retained windows. (d) uses all simulator ticks. Same and Cross are saved steps on the same or a different thread from the human, excluding mirrored actions.}
\label{fig:diagnostics}
\end{figure*}

%% file: sections/06_conclusion.tex
\section{Conclusion}
\label{sec:conclusion}
We introduced \method{} to learn proactive assistance from task graphs while keeping graph input optional at inference. Completion-conditioned QA supervises action reselection after hypothetical step completion, and graph-context dropout supports graph-on and graph-off inference with the same Planner parameters. In a controlled $3$B ablation with annotated current state, completion-conditioned QA improves step success and parallel-action rate over current-state QA under matched data budgets and training settings. Across three backbone configurations, our two-stage system improves step recognition and planning over same-backbone Direct on ProAct-75. Future work should improve cross-view perception and progress tracking over longer interactions between people and assistants.

%% file: sections/07_llm_statement.tex
\section*{LLM Usage Statement}
We used OpenAI Codex for literature search, language editing, CVPR LaTeX formatting, and figure presentation using original assets and reported measurements. The authors reviewed the assisted material and take full responsibility for the manuscript, artifacts, citations, interpretations, and reported findings.

%% file: sections/08_appendix.tex
\definecolor{codeTag}{HTML}{7254AA}
\definecolor{codeKey}{HTML}{276D92}
\definecolor{codeStatus}{HTML}{A86822}
\definecolor{codeDone}{HTML}{387957}
\definecolor{codeComment}{HTML}{657181}
\lstdefinestyle{solpaProtocol}{
  moredelim=[s][\color{codeTag}\bfseries]{<|}{|>}
}
\lstdefinestyle{solpaInput}{
  style=solpaProtocol,
  emph={Latent,episodic,structural,state,Video,Frames,Human,action,memory,recent,completed,actions},
  emphstyle=\color{codeKey}\bfseries
}
\lstdefinestyle{solpaGraph}{
  style=solpaProtocol,alsoletter={_},
  emph={task,human_now,nodes,id,name,status,thread,edges,frontier_names,legal_cross_thread_actions},
  emphstyle=\color{codeKey}\bfseries,
  emph={[2]done},emphstyle={[2]\color{codeDone}\bfseries},
  emph={[3]current},emphstyle={[3]\color{codeStatus}\bfseries},
  emph={[4]frontier},emphstyle={[4]\color{codeKey}\bfseries},
  emph={[5]wrapper},emphstyle={[5]\color{codeComment}\bfseries}
}

This supplement presents method details in \cref{app:method-details}, implementation settings in \cref{app:setup}, and supplementary experiments in \cref{app:perception}. Statistical analysis and input/output templates follow in \cref{app:ablation-statistics,app:prompts}.

\section{Supplementary method details}
\label{app:method-details}
We detail local graph representation and decoding in \cref{app:literacy}, planning targets and completion-conditioned QA in \cref{app:counterfactual}, and training losses in \cref{app:losses}.

\subsection{Local graph representation and decoding}
\label{app:literacy}
The serializer records task and current-step names, local nodes with status tags, and edges. It also supports frontier, thread, and cross-thread candidate fields. The frontier lists visible next actions whose prerequisites would hold after the current step. Other feasible actions can lie outside the local view. The fields reflect the renderer's available metadata. An unmapped thread uses \texttt{serial\_main}, and an unavailable candidate list is empty. AND/OR conditions are used by the graph manager but are not serialized as separate activation expressions. QA suppresses the explicit cross-thread list while retaining the local graph and frontier fields. The local text is the Planner input, while the full task graph supplies offline labels and the graph-on action vocabulary. Representation diagnostics appear in \cref{app:graph-representation}.

At inference, the predicted task selects the graph, and the predicted step and annotated completed steps determine the local context. Names are matched exactly without regard to case. When local context is unavailable, it is omitted, while the action-name constraint remains active if the full task graph is available.

\paragraph{Constrained decoding.}
\label{app:decoding}
In the main graph-on setting, the decoder restricts action-name tokens to continuations compatible with the action vocabulary of the full task graph $G$. This vocabulary includes actions beyond the local feasible frontier. For prefix $u_{<j}$, let $\mathcal{C}_t(u_{<j})$ contain its allowed next tokens. The constrained distribution is
\begin{equation}
P_{w_d}^{G}(u_j\mid u_{<j},x_t)=
\frac{P_{w_d}(u_j\mid u_{<j},x_t)\ind[u_j\in\mathcal{C}_t(u_{<j})]}
{\sum_{v\in\mathcal{C}_t(u_{<j})}P_{w_d}(v\mid u_{<j},x_t)}.
\label{eq:mask}
\end{equation}
This is a decoding constraint~\citep{genre}, with no additional training. Vocabulary membership does not by itself certify prerequisite satisfaction or correct task identification. The main graph-off setting uses unconstrained generation with $C_t=\varnothing$.

\subsection{Planning targets and completion-conditioned questions}
\label{app:counterfactual}
Ordinary planning and completion-conditioned QA use graph-based labels with different candidate sets and conditioning states.

\paragraph{Ordinary planning targets.}
The ordinary planning target $r_t^*$ is the cached \texttt{next\_action} label produced by offline graph-based planning rules. These rules rank graph-feasible actions drawn from the annotated future sequence, falling back to feasible graph actions. This selection can include same-thread actions, while the QA teacher $A_G$ considers only legal cross-thread candidates. The sequence $\pi_t^*$ uses the graph manager's ordered remaining steps when available, otherwise the record's subsequent human-step annotations. This ordering specifies remaining task steps and can differ from the person's realized continuation. ``Terminate'' marks completion in the remaining-step format. These base targets are retained when graph context and auxiliary QA are omitted. Thus, H-only in \cref{tab:ablation} removes explicit graph input and QA, not graph-derived planning labels. The candidate completion $u$ and recomputed QA answer $y^*_{t,u}$ belong to the separate auxiliary objective.

\paragraph{Completion questions and graph-based labels.}
The QA teacher $A_G$ generates labels offline from task-graph rules, without training a separate model.
The QA pool contains $2{,}034$ completion-conditioned questions across $60$ tasks. The main training recipe selects this type, called \texttt{counterfactual-unlock} in the data and Y2 in the paper. Current-state QA (Y1) serves as a training control in \cref{tab:ablation}. It uses the same auxiliary pool size and training settings as Y2, with current-state questions and targets instead. \Cref{fig:counterfactual} illustrates both types. We construct Y2 in four steps.
\begin{itemize}[leftmargin=*,itemsep=1pt,topsep=3pt]
\item \textbf{Step 1.} Compute legal actions from $G$ and $D_t$, excluding the human's current step. Group them using the graph manager's execution-thread assignments.
\item \textbf{Step 2.} Select $u$ as the first unfinished, non-current action from legal cross-thread actions, then other legal actions, and finally remaining steps. Legal candidates are ordered by action name.
\item \textbf{Step 3.} Set $D'_t=D_t\cup\{u\}$, keep $z_t^{\mathrm{step}}$ fixed, and recompute legal cross-thread actions. Apply $A_G$ to obtain $y^*_{t,u}$, or \waitaction{} when no candidate remains.
\item \textbf{Step 4.} Pair that answer with $q_t(u)$ and the local text view $G_t^{\mathrm{QA}}$ of the original state. The completion assumption appears in the question, not as an updated node status in the Planner's graph input.
\end{itemize}
The teacher uses the full task graph $G$, including AND/OR conditions and thread assignments. Its graph can contain actions absent from the Planner's local text $G_t^{\mathrm{QA}}$. The remaining-step fallback makes the construction a symbolic completion query rather than an executed trajectory.

\paragraph{State-conditioned entropy score.}
We use the thread-mixing criterion of ProAct-Helper~\citep{zhu2026proact} to rank the teacher's legal cross-thread candidates. For a query with completed set $D$ and candidate $a$, let $h_k$ count completed action nodes in thread $k$, and let $b_k$ be one if $a$ belongs to that thread and zero otherwise. The score is
\begin{equation}
H_{\mathrm{mix}}(D,a)=\sum_k w_k\big[-p_k\log_2p_k-(1-p_k)\log_2(1-p_k)\big],
\label{eq:teacher_entropy}
\end{equation}
where $p_k=h_k/(h_k+b_k)$ and $w_k=(h_k+b_k)/\sum_j(h_j+b_j)$. Empty threads are omitted and $0\log 0=0$. Completed actions initialize the human/world history. Robot history is empty before adding the candidate. For Y2, $D=D'_t$, including $u$ in the completion counts. Structural nodes, ``Terminate'', and \waitaction{} are not counted. The teacher minimizes this score, resolving ties within $10^{-9}$ by action-name order. Hence candidates on the same thread tie, and a previously untouched thread has zero mixing. The inherited score constructs labels offline. The Planner learns from these labels and decodes its own action at inference.

\paragraph{Worked completion example.}
In \cref{fig:counterfactual}, $D_t$ contains collecting books and papers, placing batteries and glue on the shelf, and putting stationery into the pen holder. The human is placing book pages in a bookend. The current-state teacher selects ``Discard tissue''. Assuming its completion changes the target to ``Organize the mouse'', which was already eligible on another thread. The example illustrates reselection among remaining actions. Other queries make another action eligible or yield \waitaction. The photographs are action references. The tissue image comes from a separate recording.

\subsection{Loss definitions}
\label{app:losses}
For a serialized target $y$, let $\mathcal{T}(y)$ index its supervised tokens. The token loss is
\begin{equation}
\ell_w(y\mid x)=-\frac{1}{|\mathcal{T}(y)|}\sum_{j\in\mathcal{T}(y)}\log P_w(y_j\mid x,y_{<j}).
\label{eq:token_loss}
\end{equation}
Prompt, padding, and masked prefix tokens do not contribute. Perception targets contain the annotated trigger, task, and step fields. Planning targets contain the future-step sequence and assistant action, with the annotated perception fields supplied as a teacher-forced prefix and masked from the planning loss. QA targets contain the teacher-selected action or \waitaction.

We use the hierarchical binding loss of ProAct-Helper~\citep{zhu2026proact}. Let $\mathbf{h}_i^a$ denote the representation of output field $a\in\{\mathrm{trig},\mathrm{task},\mathrm{step}\}$ in a trigger-positive example. A projection $g$ maps the representations into a common $d_{\mathrm{bind}}$-dimensional space. Write $\widetilde{\mathbf{h}}_i^a=g(\mathbf{h}_i^a)/\|g(\mathbf{h}_i^a)\|_2$ and $c_{ij}^{ab}=(\widetilde{\mathbf{h}}_i^a)^\top\widetilde{\mathbf{h}}_j^b$. For $N\geq2$ valid pairs and temperature $\tau$, the symmetric loss is
\begin{equation}
\mathcal{B}(a,b)=-\frac{1}{2N}\sum_{i=1}^{N}\left[
\log\frac{\exp(c_{ii}^{ab}/\tau)}{\sum_{j=1}^{N}\exp(c_{ij}^{ab}/\tau)}+
\log\frac{\exp(c_{ii}^{ab}/\tau)}{\sum_{j=1}^{N}\exp(c_{ji}^{ab}/\tau)}\right].
\label{eq:perception_binding}
\end{equation}
Thus $\mathcal{L}_{\mathrm{trig2task}}=\mathcal{B}(\mathrm{trig},\mathrm{task})$ and $\mathcal{L}_{\mathrm{task2step}}=\mathcal{B}(\mathrm{task},\mathrm{step})$. Matching fields from the same example form positive pairs, while fields from other examples provide negatives. These losses train the Perceiver independently of the Planner, with binding settings in \cref{app:setup}.

The Planner combines separately normalized planning and QA losses as defined in \cref{eq:planner_total_loss}. An auxiliary batch accompanies each planning minibatch, and the QA loader cycles as needed. The QA-pool setting controls the auxiliary pool size, not the frequency or weight of the QA loss. Both terms update the Planner's trainable parameters. Perceiver optimization is separate.

\section{Training and inference settings}
\label{app:setup}
Graph-context dropout applies to trigger-positive planning examples with a video-compatible task graph and renderable local text. QA examples retain their graph text.
The Perceiver and Planner are trained separately. The $3$B/$7$B models initialize from Qwen2.5-VL, and the $8$B model from Qwen3-VL. Planner training starts from a fresh pretrained backbone rather than the trained Perceiver parameters. Adaptation uses LoRA together with stage-specific input embeddings and output modules. The remaining backbone parameters are frozen. \Cref{tab:training-settings} summarizes the main Planner recipe, which uses the $10$-epoch checkpoint. Experiment-specific settings appear in \cref{app:perception}.

Direct and the \plannerhead{} Planner use the same $1{,}905$ training videos and epoch-$10$ checkpoints. Both use annotated completed-step history, completion-conditioned QA, and graph-context dropout with the settings in \cref{tab:training-settings}. Direct supervises all five output fields and uses learning rates of $5\times10^{-5}$ at $3$B and $2.5\times10^{-5}$ at $7$B and $8$B. \plannerhead{} trains perception and planning separately, with the planning loss applied only to remaining steps and the action.

\begin{table}[htbp]
\centering
\caption{\textbf{Main training and inference settings.} The QA-pool ratio determines pool size, while $\lambda_{\mathrm{QA}}$ weights the auxiliary loss.}
\label{tab:training-settings}
\small
\setlength{\tabcolsep}{6pt}
\renewcommand{\arraystretch}{1.10}
\begin{tabularx}{\linewidth}{@{}L{0.32\linewidth}X@{}}
\toprule
Setting & Value\\
\midrule
\multicolumn{2}{c}{\textit{Planner optimization}}\\
\midrule
LoRA rank & $32$\\
LoRA $\alpha$ & $32$\\
LoRA dropout & $0.05$\\
LoRA targets & Attention projections (query, key, value, and output) and MLP projections (gate, up, and down)\\
Training duration & $10$ epochs\\
Learning rate & $2\times10^{-5}$\\
Precision & BF16\\
Training devices & $8$\\
Per-device batch size & $1$ video chunk\\
Gradient accumulation & $2$ steps\\
\midrule
\multicolumn{2}{c}{\textit{Inputs and graph context}}\\
\midrule
Video context & Up to $5$ extracted frames\\
Frame stride & $3$ extracted frames\\
History window $K$ & $12$ completed steps\\
Future-step target & Remaining-step mode (annotated-sequence fallback)\\
Graph format & Compact YAML\\
Graph dropout $d$ & $0.7$\\
\midrule
\multicolumn{2}{c}{\textit{Auxiliary supervision}}\\
\midrule
QA type & Completion-conditioned (Y2)\\
QA-pool ratio & $0.06$\\
QA loss weight $\lambda_{\mathrm{QA}}$ & $0.10$\\
QA update frequency & One auxiliary batch per planning minibatch\\
QA batch size & $1$\\
\midrule
\multicolumn{2}{c}{\textit{Inference}}\\
\midrule
Inference decoding & Greedy\\
Inference graph dropout & None\\
Perceiver generation limit & $96$ new tokens\\
Planner generation limit & $192$ new tokens\\
$7$B action-field recovery & Up to $32$ new tokens for an incomplete action field\\
Graph-on decoding & Task-graph action vocabulary\\
Graph-off decoding & Unconstrained action-name generation\\
\bottomrule
\end{tabularx}
\end{table}

The Perceiver uses binding weights $\lambda_{\mathrm{tt}}=0.3$ and $\lambda_{\mathrm{ts}}=0.5$, projection dimension $256$, temperature $\tau=0.07$, and no additional trigger-discrimination loss. The Planner's perception prefix is teacher-forced during training, predicted by the Perceiver at inference, and annotated in oracle-perception evaluation. Completed history uses benchmark annotations. QA loss supervises answer tokens, masking prompt and graph tokens. Input/output templates appear in \cref{app:prompts}.

\paragraph{Evaluation sets and scoring.}
Our newly evaluated planning results in \cref{tab:main,tab:availability} use $14{,}299$ decisions from $257$ videos. Incorrect task predictions remain in the evaluation. Waits, unparseable outputs, and invalid actions contribute zero to \ac{ss} and \ac{pa}. A missing prediction record stops evaluation. \Cref{tab:ablation} uses a separate set of $1{,}537$ decisions from $47$ videos with annotated current state. Published baseline results retain their original evaluation protocols.

\Cref{fig:diagnostics}(c) uses $28{,}808$ windows for \plannerhead{}, $29{,}564$ for Direct, and $23{,}411$ for GPT-5.4. Gemini-3.1 and Qwen3.6 each use $23{,}622$ windows. The $756$-window difference between \plannerhead{} and Direct comes from incomplete final chunks. Task prediction errors remain in the diagnostic counts.

The simulation set contains the $257$ best-view test videos remaining after excluding $259$ UCF-Crime videos without task graphs or step annotations. All methods use these videos, and outcome percentages are computed over each method's own simulator ticks.

\paragraph{Evaluation split check.}
\label{app:split-check}
Main results use the released benchmark split, in which some source recordings occur in both training and test partitions. Excluding the $18$ affected test videos from evaluation of the existing $3$B graph-on checkpoint gives $30.22\%$ \ac{ss} and $21.91\%$ \ac{pa} on $498$ videos. This check evaluates the fixed checkpoint on a filtered test set.

\paragraph{Perception metric definitions.}
\label{app:metric-definitions}
We retain the benchmark metric names in \cref{tab:main}. Task and step \ac{acc} use $\mathrm{TP}/(\mathrm{TP}+\mathrm{FP}+\mathrm{FN})$ with pooled counts. This is a Jaccard score, not the fraction of correctly classified windows. Trigger \ac{acc} instead uses $(\mathrm{TP}+\mathrm{TN})/(\mathrm{TP}+\mathrm{TN}+\mathrm{FP}+\mathrm{FN})$. Here TP, TN, FP, and FN denote true positives, true negatives, false positives, and false negatives. For each field, \ac{macc} averages per-class Jaccard scores and \ac{mf1} averages per-class F1 scores. Aggregate F1 uses $2\mathrm{TP}/(2\mathrm{TP}+\mathrm{FP}+\mathrm{FN})$. The jointly correct shares in \cref{fig:diagnostics}(c) count windows directly and therefore differ from task/step \ac{acc}.

\paragraph{Simulator outcome definitions.}
\label{app:diagnostic-definitions}
\Cref{fig:diagnostics}(d) partitions all decision ticks into five outcomes. Wait denotes no assistant action. Mirror duplicates the human's next action. Same and Cross denote non-mirroring saved-step contributions within and outside the human's execution thread, respectively. Off-plan denotes an in-task legal action outside the tick's remaining-step set, which does not advance the trajectory. The reported non-mirroring contribution share is Same plus Cross. All five shares use all decision ticks as the denominator, whereas trajectory \ac{pa} is normalized over effective actions.

\section{Supplementary experiments}
\label{app:perception}
We first compare Direct inference configurations (\cref{app:direct-context}) and inference inputs to the $8$B system (\cref{app:qwen3vl8b}). We then analyze graph-context dropout (\cref{app:dropout}), planning on held-out tasks (\cref{app:task-ood}), and graph-representation diagnostics (\cref{app:graph-representation}).

\subsection{Direct inference with optional task structure}
\label{app:direct-context}
Direct jointly predicts perception and planning outputs from video.
\Cref{tab:direct-context} compares its graph-on/off modes at $3$B, $7$B, and $8$B with parameters fixed within each pair.
Direct first generates all five output fields from video. In graph-on mode, a positive trigger initiates a second pass with graph text, the action-name constraint, and annotated completed-step history. Graph-off uses only the first pass.
The \plannerhead{} results in \cref{tab:availability} provide a same-backbone comparison under predicted perception.

\begin{table}[htbp]
\centering
\caption{\textbf{Direct inference with and without graph guidance.} Parentheses give off $-$ on.}
\label{tab:direct-context}
\begingroup
\small
\setlength{\pairedscorewidth}{52pt}
\setlength{\tabcolsep}{3pt}
\renewcommand{\arraystretch}{1.12}
\begin{tabular}{@{}ccNNN@{}}
\toprule
Scale & Mode & \acs*{ss} (\%) $\uparrow$ & \acs*{pa} (\%) $\uparrow$ & \acs*{ed} $\downarrow$ \\
\midrule
\multirow{2}{*}{$3$B} & on & 28.00\deltaempty & 22.27\deltaempty & 4.00\deltaempty \\
& off & 25.80\neutraldelta{-2.20} & 22.01\neutraldelta{-0.26} & 4.13\neutraldelta{+0.13} \\
\midrule
\multirow{2}{*}{$7$B} & on & 28.90\deltaempty & 21.66\deltaempty & 3.91\deltaempty \\
& off & 23.38\neutraldelta{-5.52} & 20.09\neutraldelta{-1.57} & 4.00\neutraldelta{+0.09} \\
\midrule
\multirow{2}{*}{$8$B} & on & 23.36\deltaempty & 21.61\deltaempty & 4.06\deltaempty \\
& off & 16.88\neutraldelta{-6.48} & 20.91\neutraldelta{-0.70} & 4.41\neutraldelta{+0.35} \\
\bottomrule
\end{tabular}
\endgroup
\end{table}

Switching Direct to graph-off increases \ac{ed} and reduces \ac{ss} and \ac{pa} at all three scales.
Its \ac{ss} losses range from $2.20$ to $6.48$ points.
For $3$B Direct, a $0.26$-point \ac{pa} decline accompanies a $2.20$-point \ac{ss} decline.

In graph-off mode, \plannerhead{} achieves higher \ac{ss} and \ac{pa} and lower \ac{ed} than Direct at every scale.
Its \ac{ss} also exceeds graph-on Direct by $3.05$, $3.41$, and $8.94$ points at $3$B, $7$B, and $8$B, respectively.
Its \ac{pa} advantage holds within each graph mode (as shown in \cref{fig:teaser}(d)).
This comparison evaluates the combined training and input design, while \cref{tab:ablation} separately tests the auxiliary supervision.

\subsection{Graph-mode effects with Perceiver output and annotated state}
\label{app:qwen3vl8b}
\cref{tab:qwen3vl8b-context} compares the $8$B Direct system and one trained \plannerhead{} checkpoint under two state inputs and two graph modes. Direct generates trigger, task, step, future steps, and the next action jointly from video. For \plannerhead{}, Perceiver output supplies estimated trigger, task, and step, while annotated state substitutes their benchmark labels. Both \plannerhead{} rows use annotated completed-step history. For \plannerhead{}, each graph-mode pair fixes the model parameters and state source while jointly changing graph text and the action-name decoding constraint. This is an inference-input ablation of the trained $8$B system.

\begin{table}[htbp]
\centering
\caption{\textbf{State and graph inputs at $8$B.} \plannerhead{} receives Perceiver output or benchmark-annotated trigger, task, and step. Both \plannerhead{} rows use annotated completed-step history. \acs*{ss} and \acs*{pa} are percentages. Parentheses give off $-$ on.}
\label{tab:qwen3vl8b-context}
\begingroup
\small
\setlength{\pairedscorewidth}{52pt}
\setlength{\tabcolsep}{3pt}
\renewcommand{\arraystretch}{1.12}
\begin{tabular}{@{}l@{\hspace{7pt}}NNN@{\hspace{7pt}}NNN@{}}
\toprule
& \multicolumn{3}{c}{Graph-on} & \multicolumn{3}{c}{Graph-off} \\
\cmidrule(lr){2-4}\cmidrule(lr){5-7}
Variant & \acs*{ss} $\uparrow$ & \acs*{pa} $\uparrow$ & \acs*{ed} $\downarrow$ & \acs*{ss} $\uparrow$ & \acs*{pa} $\uparrow$ & \acs*{ed} $\downarrow$ \\
\midrule
Direct & 23.36\deltaempty & 21.61\deltaempty & 4.06\deltaempty & 16.88\neutraldelta{-6.48} & 20.91\neutraldelta{-0.70} & 4.41\neutraldelta{+0.35} \\
\plannerhead{} (Perceiver output) & 33.37\deltaempty & 24.10\deltaempty & 3.80\deltaempty & 32.30\neutraldelta{-1.07} & 23.94\neutraldelta{-0.16} & 3.82\neutraldelta{+0.02} \\
\plannerhead{} (annotated state) & 42.53\deltaempty & 27.56\deltaempty & 2.54\deltaempty & 42.03\neutraldelta{-0.50} & 26.49\neutraldelta{-1.07} & 2.54\neutraldelta{0.00} \\
\bottomrule
\end{tabular}
\endgroup
\end{table}

With Planner parameters fixed, replacing Perceiver output with annotated state raises \ac{ss} by $9.16$ points in graph-on and $9.73$ points in graph-off. The corresponding \ac{pa} gains are $3.46$ and $2.55$ points. More accurate state input therefore benefits both configurations. Removing graph input reduces \plannerhead{} \ac{ss} by $1.07$ points with Perceiver output and $0.50$ points with annotated state, while \ac{pa} declines by $0.16$ and $1.07$ points. These input comparisons show that graph-off action selection remains useful under both state sources. They complement the controlled training comparisons in \cref{tab:ablation}.

\subsection{Graph-context dropout}
\label{app:dropout}
We train $3$B H+G models for $10$ epochs on the task-stratified subset with $d\in\{0.1,0.3,0.5,0.7\}$ and no auxiliary QA. Whole-context dropout retains video, annotated state, completed history, and planning targets. Each checkpoint is evaluated in both graph modes with oracle perception and no random omission at evaluation. Graph-off removes both graph text and its decoding constraint. \Cref{tab:dropout} gives the values plotted in \cref{fig:results}(a) and (b). The $d=0.7$ column matches H+G in \cref{tab:ablation}.

\begin{table}[htbp]
\centering
\caption{\textbf{Graph-context dropout sweep.} All $3$B H+G runs use $10$ epochs and oracle perception. Scores are percentages. Bold/underline mark the best/second-best scores for each metric and mode.}
\label{tab:dropout}
\small
\setlength{\tabcolsep}{8pt}
\renewcommand{\arraystretch}{1.12}
\begin{tabular}{@{}llrrrr@{}}
\toprule
Metric & Mode & $d=0.1$ & $d=0.3$ & $d=0.5$ & $d=0.7$\\
\midrule
\multirow{2}{*}{\acs*{ss} $\uparrow$} & Graph-on & 34.48 & 34.03 & \underline{34.94} & \textbf{35.20}\\
 & Graph-off & \underline{34.16} & \textbf{35.46} & 32.60 & 32.79\\
\addlinespace[3pt]
\multirow{2}{*}{\acs*{pa} $\uparrow$} & Graph-on & 22.58 & \textbf{24.01} & \underline{23.75} & 22.51\\
 & Graph-off & 14.90 & \underline{22.12} & \textbf{23.75} & 21.34\\
\bottomrule
\end{tabular}
\end{table}
At $d=0.1$, graph-off \ac{ss} nearly matches graph-on ($34.16\%$ and $34.48\%$), but \ac{pa} trails by $7.68$ points. Preserving successful step selection therefore does not by itself preserve parallel assistance. The \ac{pa} gap falls to $1.89$, $0$, and $1.17$ points at $d=0.3$, $0.5$, and $0.7$, respectively. Greater exposure to omitted context in these runs supports parallel action selection without graph input.

The preferred dropout rate depends on the metric. Graph-off \ac{ss} peaks at $d=0.3$, while graph-off \ac{pa} peaks at $d=0.5$, where both modes reach $23.75\%$. The fixed $d=0.7$ setting gives the highest graph-on \ac{ss} ($35.20\%$) with a $1.17$-point \ac{pa} gap. This sweep characterizes the tradeoff in H+G training before adding the completion-conditioned supervision evaluated in \cref{tab:ablation}.

\subsection{Planning on held-out tasks}
\label{app:task-ood}
We test task-identity shift in a separate $3$B Planner experiment. Ten task categories, five from COIN and five from Ego-Exo4D, are removed from both the video training split and the auxiliary Y2 QA data. This leaves $199$ training videos from $64$ observed task categories, compared with $240$ videos before the holdout. The held-out evaluation manifest contains all $289$ videos for those ten categories, with no video overlap with training.

We train only the Qwen2.5-VL-$3$B Planner with a frozen backbone and rank-$32$ \ac{lora} for $10$ epochs using eight GPUs, a global batch size of $8$, a learning rate of $2\times10^{-5}$, and BF16. Training uses compact-YAML graph text with dropout $d=0.7$, no completed-step history, and Y2 supervision with a QA-pool ratio of $0.06$ and loss weight $0.10$. The E-w2 evaluation supplies annotated trigger, task, and step. Each graph-on/off pair evaluates the same epoch-$10$ checkpoint.

The original graph-on/off comparison constrains next-action decoding to all real action names in the full task graph plus ``Wait / None''. This vocabulary specifies the task's action set without filtering by current prerequisites or remaining steps. Graph-on/off here toggles graph text only, while the main comparison in \cref{tab:availability} also switches the action-name constraint.

\begin{table}[htbp]
\centering
\caption{\textbf{Task-identity holdout.} The first two rows compare graph text on/off while retaining the action-name constraint. These rows use different data splits. The added row removes both graph text and the action-name constraint on the ten held-out tasks, with a reported invalid-name rate of $16.40\%$. Dashes denote settings without reported results. Scores are percentages.}
\label{tab:task-ood}
\small
\setlength{\tabcolsep}{8pt}
\renewcommand{\arraystretch}{1.12}
\begin{tabular}{@{}lrrrr@{}}
\toprule
& \multicolumn{2}{c}{Graph-on} & \multicolumn{2}{c}{Graph-off}\\
\cmidrule(lr){2-3}\cmidrule(lr){4-5}
Evaluation set & \acs*{ss} $\uparrow$ & \acs*{pa} $\uparrow$ & \acs*{ss} $\uparrow$ & \acs*{pa} $\uparrow$\\
\midrule
Seen-task reference & 30.84 & 21.67 & 26.61 & 24.92\\
\midrule
\rowcolor{rowblue}Ten held-out tasks & 29.26 & 25.15 & 26.94 & 24.44\\
\addlinespace[3pt]
Ten held-out tasks, no vocabulary & -- & -- & 26.86 & 23.00\\
\bottomrule
\end{tabular}
\end{table}

On the ten held-out tasks, graph-on reaches $29.26\%$ \ac{ss} and $25.15\%$ \ac{pa}, while graph-off reaches $26.94\%$ and $24.44\%$ (as reported in \cref{tab:task-ood}). Omitting graph text lowers \ac{pa} by $0.71$ points and \ac{ss} by $2.32$ points. These results support assistance selection on unseen task identities without graph text when the task-specific action vocabulary remains available. The seen-task row provides context from a different training and evaluation split, rather than a matched estimate of the cost of task shift. Confidence intervals are unavailable for these pilot results.

We additionally evaluate the held-out tasks without either graph text or the task-specific action vocabulary. This setting yields $26.86\%$ \ac{ss} and $23.00\%$ \ac{pa} (as reported in \cref{tab:task-ood}). Relative to the original graph-text-off scores with the vocabulary, the decreases are $0.08$ and $1.44$ percentage points, respectively. Compared with the original graph-on setting, the decreases are $2.40$ and $2.15$ points. These point estimates support assistance selection on held-out task identities with both graph text and the action-name constraint omitted.

The invalid action-name rate is $16.40\%$, corresponding to $3{,}021$ of $18{,}424$ non-Wait outputs. Action names are matched to canonical step names at a similarity threshold of $0.8$ before task-graph membership is checked. Unparseable outputs count as invalid. Generating a recognized action name therefore remains a limitation even though SS changes little. This evaluation uses annotated current state and omits completed-step history. Testing altered prerequisites and online state estimation would establish how these results extend to changing task rules and autonomous operation.

\subsection{Graph-representation diagnostics}
\label{app:graph-representation}
\begin{figure}[htbp]
\centering
\begin{minipage}[t]{0.51\linewidth}
\vspace{0pt}\centering
\textbf{(a) Rendered task graph}\par\smallskip
\includegraphics[width=\linewidth]{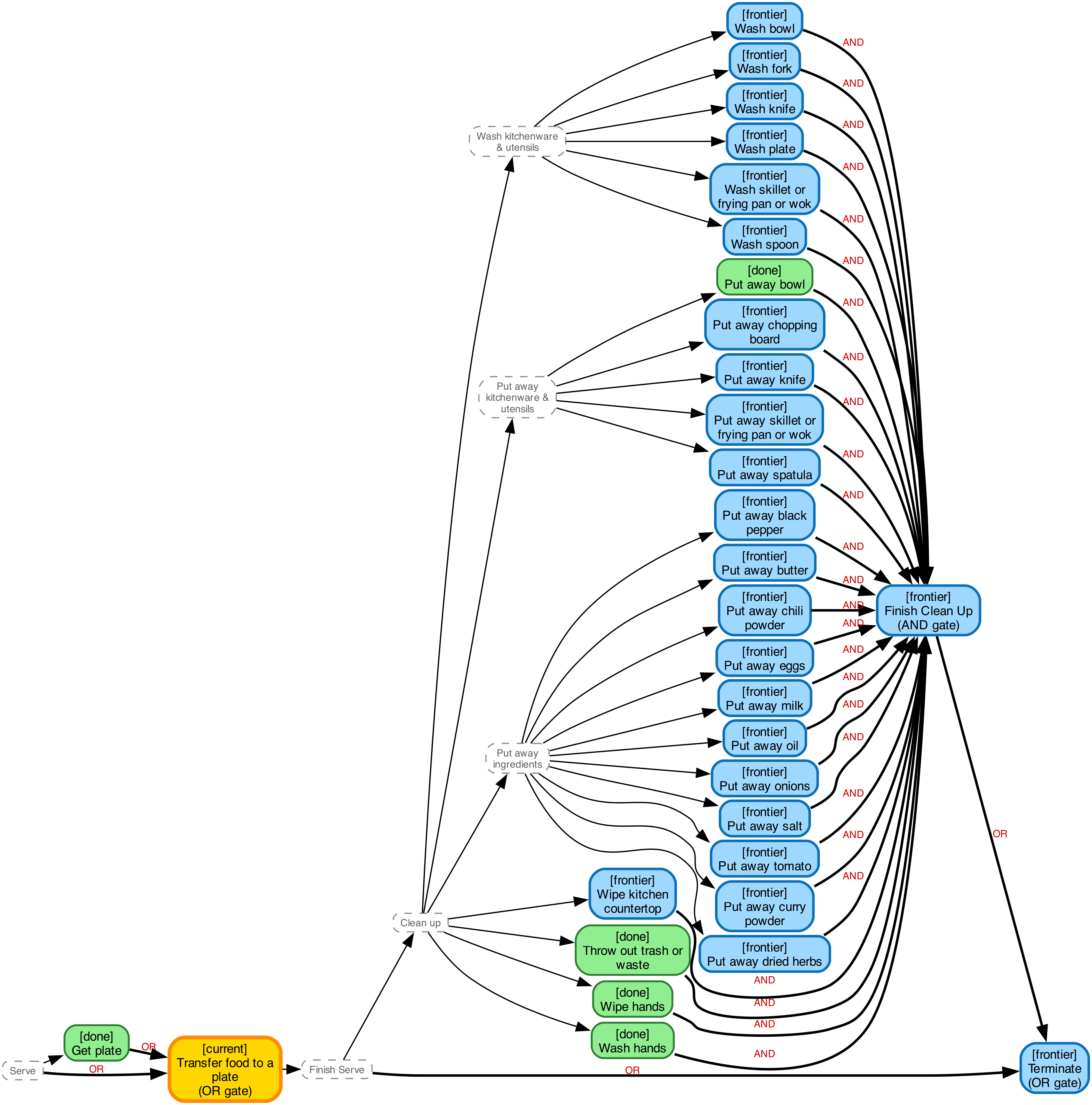}
\end{minipage}\hfill
\begin{minipage}[t]{0.46\linewidth}
\vspace{0pt}\centering
\textbf{(b) Text serialization (excerpt)}\par\smallskip
\begin{tcblisting}{enhanced,listing only,
  colback=white,colframe=black,boxrule=0.4pt,arc=0pt,
  left=3pt,right=2pt,top=2pt,bottom=2pt,
  listing options={style=solpaGraph,basicstyle=\ttfamily\fontsize{6.7}{8.2}\selectfont,
    columns=fullflexible,breaklines=true,keepspaces=true,showstringspaces=false}}
<|subgraph|>
task: Cooking Scrambled Eggs
human_now: Transfer food to a plate
nodes:
  - id: 623
    name: Get plate [done]
    status: done
    thread: serial_main
  - id: 634
    name: Transfer food to a plate [current]
    status: current
    thread: serial_main
  - id: 654
    name: Wash kitchenware & utensils [wrapper]
    status: wrapper
    thread: serial_main
  - id: 655
    name: Wash bowl [frontier]
    status: frontier
    thread: serial_main
  # Other nodes omitted.
edges: [[623, 634], [654, 655],
        [655, 1005]]
  # Other edges omitted.
frontier_names: ["Wash bowl"]
  # Other frontier names omitted.
legal_cross_thread_actions: []
<|/subgraph|>
\end{tcblisting}
\end{minipage}
\caption{\textbf{Rendered and serialized task graph for Cooking Scrambled Eggs.} The person is transferring food to a plate. The image displays AND/OR joins, while the text excerpt lists corresponding nodes, state tags, and edges.}
\label{fig:graph-rendering-example}
\end{figure}

An annotated task graph can be presented as a rendered image or serialized text. \Cref{fig:graph-rendering-example} places both views of a ``Cooking Scrambled Eggs'' state side by side. The rendering exposes cleanup branches and AND/OR joins spatially, while the text exposes exact node names, statuses, and edges. The text panel abbreviates the serialized format for readability. AND/OR gate labels in the image are not separate fields in the text view.

\begin{table}[htbp]
\centering
\caption{\textbf{Exploratory graph-representation diagnostics.} Accuracy, \acs*{ss}, and \acs*{pa} are percentages. Each group uses a separate evaluation protocol.}
\label{tab:graph-rendering-diagnostic}
\small
\setlength{\tabcolsep}{4pt}
\renewcommand{\arraystretch}{1.12}
\begin{tabularx}{\linewidth}{@{}L{0.29\linewidth}XC{0.11\linewidth}C{0.09\linewidth}C{0.09\linewidth}@{}}
\toprule
System & Input & Acc. (\%) & \acs*{ss} (\%) & \acs*{pa} (\%)\\
\midrule
\multicolumn{5}{c}{\textit{Node-label reading}}\\
\midrule
Qwen2.5-VL-$3$B & Rendered graph & $0.0$ & -- & --\\
Qwen2.5-VL-$3$B & Text serialization & $22.6$ & -- & --\\
\acs*{ocr} baseline & Rendered graph & $5.3$ & -- & --\\
\midrule
\multicolumn{5}{c}{\textit{Graph questions ($79$ windows)}}\\
\midrule
GPT-5.4 & Rendered graph & $30.4$ & -- & --\\
GPT-5.4 & Text-only condition & $21.5$ & -- & --\\
\midrule
\multicolumn{5}{c}{\textit{Oracle-perception planning}}\\
\midrule
Image-graph planner & Rendered graph & -- & $34.0$ & $24.5$\\
No-graph baseline & No graph & -- & $31.8$ & $27.4$\\
\bottomrule
\end{tabularx}
\end{table}

The node-label probe in \cref{tab:graph-rendering-diagnostic} records $22.6\%$ accuracy for Qwen2.5-VL-$3$B with text serialization and $0.0\%$ with the rendered graph. This difference motivates exposing exact action names directly in text. A separate GPT-5.4 graph-question probe gains $8.9$ points with the rendered graph, indicating that the utility of visual structure depends on the model and task. Image-graph planning improves \ac{ss} by $2.2$ points but lowers \ac{pa} by $2.9$ points against the no-graph baseline. These probes use separate protocols and support the choice of an accessible representation without establishing a universal advantage for graph images or text.

\section{Statistical analysis of the training ablation}
\label{app:ablation-statistics}
We compare Y2 with H+G in \cref{tab:ablation} using $10{,}000$ paired video-cluster bootstrap resamples~\citep{field2007bootstrap}. Videos are resampled as clusters, preserving their scored windows and using the same sampled videos for both models. \Cref{tab:ablation-intervals} reports uncertainty in their score differences.

\begin{table}[htbp]
\centering
\caption{\textbf{Paired uncertainty estimates for Y2 over H+G.} Gains and $95\%$ confidence intervals are in percentage points. The bootstrap varies evaluation videos with trained models fixed.}
\label{tab:ablation-intervals}
\small
\setlength{\tabcolsep}{9pt}
\renewcommand{\arraystretch}{1.12}
\begin{tabular}{@{}llrrr@{}}
\toprule
Mode & Metric & Gain & $95\%$ CI & $p$-value\\
\midrule
Graph-on & \acs*{pa} & $+3.84$ & $[0.99,6.64]$ & $0.0022$\\
Graph-off & \acs*{pa} & $+4.94$ & $[1.06,10.95]$ & $0.0016$\\
Graph-off & \acs*{ss} & $+5.47$ & $[-0.27,10.62]$ & $0.065$\\
\bottomrule
\end{tabular}
\end{table}

Both \ac{pa} intervals exclude zero, supporting a benefit from adding Y2 supervision in both graph modes. The graph-off \ac{ss} interval includes zero, so the statistical evidence is stronger for \ac{pa}. These intervals quantify evaluation-video uncertainty for fixed checkpoints, not variation across training runs.

The matched Y1 and Y2 rows in \cref{tab:ablation} address a separate question about auxiliary content. Their point estimates compare current-state and completion-conditioned questions and targets under the same pool size and training settings. The bootstrap intervals above compare Y2 with H+G, not Y1. Together, these comparisons assess adding QA and choosing its content, while leaving changes to question wording and answer targets coupled.

\clearpage
\section{Prompt and output templates}
\label{app:prompts}
The example in \cref{fig:counterfactual} illustrates the shared system prompt (\cref{app:prompt-system}), Perceiver inputs and outputs (\cref{app:prompt-perceiver}), and Planner prefix and continuation (\cref{app:prompt-planner}). Bracketed placeholders explain images and metadata, while node-status tags are literal. Ellipses omit nodes and edges.
\newtcblisting{promptbox}[2][]{enhanced,breakable,listing only,
  colback=white,colframe=black,colbacktitle=black,coltitle=white,
  title={#2},fonttitle=\bfseries,halign title=center,
  boxrule=0.6pt,arc=2mm,left=2mm,right=2mm,top=1.5mm,bottom=1.5mm,
  toptitle=1.1mm,bottomtitle=1.1mm,before skip=6pt,after skip=9pt,
  listing options={style=solpaProtocol,basicstyle=\ttfamily\footnotesize,columns=fullflexible,
    breaklines=true,breakatwhitespace=false,keepspaces=true,showstringspaces=false,#1}}

\subsection{Shared system prompt}
\label{app:prompt-system}
Both stages use the following system message in the reported configuration. The completed-history and remaining-steps instructions are enabled by the corresponding training settings.
\begin{promptbox}{Shared System Prompt}
You are a proactive video assistant.
Observe the scene, decide whether to trigger a proactive response,
and if so, predict the current task and step, upcoming human steps,
and the next robot action.
Output the following tags in order: trigger, task, step, future steps, next action.
Use none inside tags when information is unavailable.
Use the provided completed action history to avoid predicting already-done steps.
Predict all remaining human steps until task completion (include Terminate when the human is done).
Predict the next robot action.
End your response with <|im_end|>.
\end{promptbox}
Here, ``human steps'' names the future-step field in the prompt. Its supervised sequence follows the graph-manager ordering when available, as defined in \cref{sec:history}.

\subsection{Perceiver input and output}
\label{app:prompt-perceiver}
The user message contains the video keyframes, video/frame metadata, a request to analyze the current scene, and latent episodic and structural-state slot tokens. It contains no task-graph text. The following example shows the content order.
\begin{promptbox}[style=solpaInput]{Perceiver $w_p$ Input}
Latent episodic memory:
<|ep_0|> <|ep_1|>
[video keyframe images]
Latent structural state:
<|str_0|> <|str_1|>
Video: TENCENT_T03S01A04cam01
Frames: [frame indices and timestamps]
Analyze the current scene and respond proactively.
\end{promptbox}
The Perceiver receives no completed-history field and is supervised on the first three output fields. The following example shows the target output.
\begin{promptbox}{Perceiver $w_p$ Target Output}
<|trigger_start|>true<|trigger_end|>
<|task_start|>Organize Desk<|task_end|>
<|step_start|>Place the book pages in a bookend<|step_end|>
\end{promptbox}

\subsection{Planner prefix and continuation}
\label{app:prompt-planner}
The Planner receives the same keyframes and the recent completed-action history in its user message. The added history field for this state is shown below.
\begin{promptbox}[style=solpaInput]{Planner $w_d$ Completed-Action History}
Human action memory:
- recent completed actions: Collect books and papers; Place the batteries and glue on the shelf; Put stationery into the pen holder
\end{promptbox}
The three state fields in its assistant prefix contain Perceiver predictions in the main evaluation or annotated values in oracle-perception evaluation. In graph-on mode, the serialized subgraph and two procedural placeholder tokens follow that prefix. The following excerpt shows their placement and the \texttt{compact\_yaml} field format. Omitted nodes and edges are not additional generated text.
\begin{promptbox}[style=solpaGraph]{Planner $w_d$ Graph-On Assistant Prefix (Excerpt)}
<|trigger_start|>true<|trigger_end|>
<|task_start|>Organize Desk<|task_end|>
<|step_start|>Place the book pages in a bookend<|step_end|>
<|subgraph|>
task: Organize Desk
human_now: Place the book pages in a bookend
nodes:
  - id: 4
    name: Place the book pages in a bookend [current]
    status: current
    thread: serial_main
  - id: 3
    name: Collect books and papers [done]
    status: done
    thread: serial_main
  ...
edges:
  - [3, 4]
  ...
<|/subgraph|>
<|proc_0|> <|proc_1|>
\end{promptbox}
The procedural tokens are format placeholders, not a textual history. The Planner continues from this supplied prefix with the future task-step sequence followed by the assistant action. The following template shows the continuation format. Bracketed text denotes placeholders.
\begin{promptbox}{Planner $w_d$ Continuation Format}
<|future_steps_start|>[remaining-step sequence]<|future_steps_end|>
<|next_action_start|>[action name or Wait]<|next_action_end|>
\end{promptbox}
\Cref{fig:counterfactual} illustrates the auxiliary QA targets. The current-state question selects ``Discard tissue'', and assuming its completion changes the answer to ``Organize the mouse''. The full serializer also writes frontier and cross-thread summary fields, omitted from this excerpt. The text graph is a local view, while graph-on action-name decoding draws its vocabulary from the full task graph. Graph-off omits the subgraph and its decoding constraint but retains the video, state prefix, and history.

%% file: sections/07_statements.tex
\subsection*{Ethics statement}
This work uses the existing ProAct-75 benchmark to study video-based proactive assistance and evaluates action sequences in its annotated-state simulator. The auxiliary QA targets are derived from existing task graphs and annotations. Applying these models to physical assistance requires further assessment of action safety, robustness to unfamiliar situations, and the handling of visual data that may contain personal information. Appropriate human oversight and mechanisms for correcting inappropriate assistance remain important for deployment alongside people.

\subsection*{Reproducibility statement}
The method is described in \cref{sec:method}. Supervision construction and loss definitions appear in \cref{app:counterfactual,app:losses}, with training and inference settings in \cref{app:setup} and input/output templates in \cref{app:prompts}. The evaluation setup and trajectory simulation are specified in \cref{sec:setup,sec:simulation}, and \cref{app:ablation-statistics} describes the uncertainty analysis. These details specify the inputs, targets, and evaluation conditions used for the reported experiments.